%% file: main.tex
\documentclass{article}

\usepackage{microtype}
\usepackage{graphicx}
\usepackage{subcaption}
\usepackage{booktabs}
\usepackage{xurl}
\usepackage{hyperref}

\usepackage{preprint}

\usepackage{amsmath}
\usepackage{amssymb}
\usepackage{mathtools}
\usepackage{amsthm}

\usepackage[capitalize,noabbrev]{cleveref}
\theoremstyle{plain}
\newtheorem{theorem}{Theorem}[section]
\newtheorem{proposition}[theorem]{Proposition}

\newtheorem{corollary}[theorem]{Corollary}
\theoremstyle{definition}

\theoremstyle{remark}

\preprinttitlerunning{SN-Bridge: Stabilizing Off-Policy LLM RL via Joint Self-Normalization}

\begin{document}

\twocolumn[
\preprinttitle{SN-Bridge: Stabilizing Off-Policy LLM Reinforcement Learning via Joint Self-Normalization}

\begin{preprintauthorlist}
\preprintauthor{Zehua Liu}{}
\end{preprintauthorlist}

\preprintcorrespondingauthor{Zehua Liu}{liuzehua@connect.hku.hk}
\preprintkeywords{Reinforcement Learning, Large Language Models, Off-Policy Optimization, Importance Sampling, Score Centering, Mixture of Experts}

\vskip 0.3in
]

\printAffiliationsAndNotice{}

\begin{abstract}
\input{sections/00_abstract}
\end{abstract}

\input{sections/01_introduction}
\input{sections/02_preliminaries_and_theory}
\input{sections/03_method}
\input{sections/04_experiments}
\input{sections/05_related_work}
\input{sections/06_conclusion}

\bibliography{references}
\bibliographystyle{preprint}

\newpage
\appendix
\onecolumn
\input{sections/appendix}

\end{document}

%% file: sections/00_abstract.tex
Decoupled asynchronous reinforcement learning for large language models separates rollout engines from distributed learners, introducing policy staleness, training--inference mismatch from differing engines and low-bit quantization, and discrete expert routing divergence in Mixture-of-Experts (MoE) models.
Existing off-policy stabilizers trade stability against target alignment: importance sampling targets the learner policy but produces heavy-tailed ratios requiring proximal recomputation and clipping, whereas additive score centering preserves unit weights and baseline-shift invariance but anchors updates to the stale rollout policy.
Analyzing weighted-and-centered logit updates, we show that exact baseline-shift invariance holds if and only if the multiplicative weight and additive baseline are locked by one nonnegative measure---explaining clipped-IS drift and why scale-normalized bounded weights require rollout information beyond a single scalar probability.
We introduce Self-Normalized Shadow Bridge (\texttt{SN-Bridge}), which draws $M$ i.i.d.\ shadow tokens alongside each emitted token and jointly self-normalizes bridge weights and the empirical baseline over the resulting exchangeable set.
For every finite $M$, \texttt{SN-Bridge} is the exact logit gradient of a sampled-selection objective, simultaneously yielding zero baseline-shift drift, bounded per-token logit updates, and loss-path log-partition cancellation without full-vocabulary softmax or loss-side backward TP collectives.

%% file: sections/01_introduction.tex
\section{Introduction}
\label{sec:intro}

Reinforcement learning with verifiable rewards (RLVR) has become a primary driver of long-horizon mathematical and algorithmic reasoning in large language models \citep{openai2024o1,shao2024deepseekmath,deepseekai2025r1,yu2025dapo,khatri2026scaling}.
To utilize modern GPU clusters efficiently on long chain-of-thought rollouts, practical RLVR systems decouple trajectory generation from gradient computation across separate engines and node pools \citep{sheng2024hybridflow,fu2025areal,piche2025pipelinerl}: high-throughput inference engines \citep{kwon2023vllm,zheng2024sglang}---often combined with low-bit quantization---continuously sample trajectories under a behavior policy $q$, while a separate distributed training engine \citep{shoeybi2019megatron} updates the target policy $p_\theta$ and periodically broadcasts weights back to the samplers.
Consequently, the behavior distribution $q(\cdot \mid h_t)$ that generated token $y_t$ given prefix $h_t$ systematically diverges from $p_\theta(\cdot \mid h_t)$.
Three effects compound this divergence: asynchronous policy staleness (tens of optimizer steps between weight broadcasts), training--inference mismatch (TIM; \citealp{yao2025mismatch,qi2025fp16,marek2026scorecentering}) from distinct kernels, reduction orders, and low-bit quantization, and---in sparse Mixture-of-Experts (MoE) models without Rollout Router Replay \citep{ma2025r3}---discrete top-$k$ expert routing divergence.

Why is policy-gradient training so fragile under this mismatch?
Consider the standard single-token REINFORCE update $-A\,\nabla_\theta \log p_\theta(y \mid h)$ for a sampled token $y \sim q(\cdot \mid h)$ with advantage $A$ \citep{williams1992reinforce}.
On-policy ($q = p_\theta$), the score function has zero mean, $\mathbb{E}_{y \sim p_\theta}[\nabla_\theta \log p_\theta(y \mid h)] = \mathbf{0}$, so any prefix-conditioned baseline shift $b(h)$ independent of $y$ contributes zero expected update.
Off-policy ($q \neq p_\theta$), however, this cancellation breaks:
\begin{equation}
\label{eq:intro-drift}
\mathbb{E}_{y \sim q(\cdot \mid h)}\big[-b(h)\,\nabla_\theta \log p_\theta(y \mid h)\big] \neq \mathbf{0}.
\end{equation}
In group-relative RL such as GRPO \citep{shao2024deepseekmath,liu2025drgrpo} with token-mean loss aggregation, incorrect reasoning chains are typically longer than correct ones, making the token-weighted average advantage persistently negative \citep{deng2025neggrad,zhu2025negreinf}.
Under persistent negative advantage skew, this baseline-shift drift in \cref{eq:intro-drift} coherently pushes probability mass away from the rollout distribution and can accumulate across updates, driving KL divergence spikes and policy collapse.

Existing remedies fall into two seemingly opposing paradigms.
The first is \emph{multiplicative importance sampling (IS)}, which reweights each token by the density ratio $p_\theta(y)/q(y)$ to restore baseline-shift invariance while targeting $p_\theta$.
Because this ratio is unbounded and heavy-tailed under staleness and TIM, practical pipelines recompute a proximal learner policy $\pi_{\mathrm{old}}$ and stack ratio-clipping or masking heuristics such as PPO clipping \citep{schulman2017ppo}, truncated IS \citep{ionides2008tis}, CISPO \citep{minimax2025cispo}, or ICEPOP \citep{ling2025icepop}.
The second is \emph{additive score centering (SC)} \citep{marek2026scorecentering}, which replaces the learner's softmax baseline with $q$: its multiplicative weight stays identically $1$, eliminating baseline-shift drift for arbitrary divergence.
However, score centering anchors its update measure to the stale sampler $q$ rather than shifting toward $p_\theta$ \citep{marek2026scorecentering}; moreover, standard Top-$K$ implementations incur heavy per-token metadata and full-vocabulary softmax reductions, while Monte Carlo centering \citep{bai2026regularizedsc} removes Top-$K$ truncation yet remains anchored to $q$.

Our central observation is that importance sampling and score centering are endpoints of a single weighted-and-centered logit update family.
Analyzing baseline-shift invariance directly in logit space (\cref{sec:theory}), we derive a \emph{Bridge-Distribution Master Equation} (\cref{thm:master}): a weighted-and-centered update is shift-invariant if and only if its multiplicative weight and additive baseline are \emph{jointly locked} by one nonnegative measure $\Phi(p_\theta, q)$.
Choosing the geometric bridge $\Phi_\gamma = p_\theta^\gamma q^{1-\gamma}$ ($\gamma \in [0, 1]$) interpolates smoothly from score centering ($\gamma = 0$) to unclipped IS ($\gamma = 1$).
Two structural corollaries follow immediately: (i)~clipping or masking importance weights while leaving the baseline at $p_\theta$ breaks the weight--baseline lock and reintroduces baseline-shift drift (\cref{cor:clipped-is}); and (ii)~under unit expected-weight normalization, uniformly bounded shift-invariant updates must access $q$ beyond the single scalar probability $q(y)$ (\cref{cor:conservation}).

This theory directly motivates our algorithm, \emph{Self-Normalized Shadow Bridge} (\texttt{SN-Bridge}).
Alongside each emitted token, the rollout engine draws $M$ independent \emph{shadow tokens} from $q$ and transmits only their token IDs and scalar relative log-probabilities.
Because the emitted token and its $M$ shadows are exchangeable under $q$, jointly self-normalizing the bridge weights and empirical baseline over this $(M{+}1)$-token set yields an exact sample-level selection objective whose logit gradient is antisymmetric across token pairs.
This single construction simultaneously delivers four properties: (1)~exact finite-$M$ baseline-shift invariance with a clean pairwise advantage signal; (2)~uniformly bounded per-token logit updates without clipping hyperparameters; (3)~loss-path cancellation of the log-partition function, removing full-vocabulary softmax and loss-side backward TP collectives; and (4)~a single temperature $\gamma \in [0, 1]$ trading stale anchoring ($\gamma{=}0$) against ratio variance ($\gamma{=}1$), with $\gamma{=}0.5$ as a balanced default.

\paragraph{Summary of Contributions.}
\begin{itemize}
\item \textbf{Unified Bridge Theory (\cref{sec:theory}).} We characterize shift-invariant logit updates via a Master Equation (\cref{thm:master}), explaining clipped-IS drift (\cref{cor:clipped-is}) and the scale-normalized weight--baseline trade-off (\cref{cor:conservation}).
\item \textbf{Self-Normalized Shadow Bridge (\cref{sec:method}).} We propose \texttt{SN-Bridge}, proving it is the exact logit gradient of a sampled-selection objective (\cref{prop:exact-obj}) with finite-$M$ shift invariance (\cref{thm:zero-drift}), bounded logit updates (\cref{prop:bounded}), loss-path log-partition cancellation (\cref{prop:double-cancel}), and asymptotic convergence (\cref{thm:asymptotic}).
\item \textbf{Design Analysis of $\gamma$, $M$, and Sampling (\cref{sec:phase-sampling}, \cref{app:unified-4b-abl}).} We analyze the $\gamma$ trade-off, the dual role of $M$ in variance vs.\ logit-update ceiling, and why coupled stratification inflates variance over i.i.d.\ shadow draws.
\item \textbf{Asynchronous Dense and MoE Validation (\cref{sec:experiments}).} Controlled 4B and 30B-A3B MoE runs show large gains over clipped IS and, on 30B-A3B without router replay, $+8.65$~pp over Top-32 SC across all seven benchmarks at $4\times$ less metadata (with $M$ and $\gamma$ ablations in \cref{app:unified-4b-abl}).
\end{itemize}

%% file: sections/02_preliminaries_and_theory.tex
\section{Preliminaries and Unified Bridge Theory}
\label{sec:theory}

\subsection{The Push-Up / Push-Down Balance of Policy Gradients}
\label{sec:push-pull}

Consider autoregressive policy optimization over a finite vocabulary $\mathcal{V}$ of size $V = |\mathcal{V}|$.
Given prompt $x$ and prefix $h_t = (x, y_{<t})$, the learner policy produces pre-softmax logits $z = z_\theta(h_t) \in \mathbb{R}^V$ and distribution $p_\theta(v \mid h_t) = \exp(z_v)/Z(z)$, where $Z(z) = \sum_{u \in \mathcal{V}} \exp(z_u)$.
In decoupled asynchronous RL, trajectories are generated by a behavior policy $q(\cdot \mid h_t) \in \Delta(\mathcal{V})$ on separate inference engines, so $q \neq p_\theta$ under staleness, engine/quantization mismatch, and MoE routing divergence.
Given a prompt group $\{y^{(i)}\}_{i=1}^G$ with verifiable rewards, GRPO assigns strictly prompt-local advantages $A_t^{(i)} = A(x, y^{(i)})$ with zero cross-prompt coupling.

Fixing a prefix $h$ and factoring out the scalar $-A$, every policy-gradient update acts on the logits through a single-token vector $g(y; p_\theta, q) \in \mathbb{R}^V$ (contributing $-A\,(\nabla_\theta z)^\top g$ to the parameter gradient).
For standard REINFORCE, differentiating $\log p_\theta(y \mid h)$ with respect to $z$ gives
\begin{equation}
\label{eq:reinforce-tug}
g_{\mathrm{REINFORCE}}(y) = \underbrace{\delta_y}_{\text{push up } y} - \underbrace{p_\theta}_{\text{push down baseline}},
\end{equation}
where $\delta_y \in \{0, 1\}^V$ is the one-hot indicator vector at token $y$ ($(\delta_y)_v = \mathbb{I}[v = y]$).
Intuitively, \cref{eq:reinforce-tug} is a \emph{tug-of-war} over the vocabulary: it pushes up the logit of the sampled token $y$ by $+1$ and pulls down every token $v$ proportionally to the baseline $p_\theta(v)$, keeping total logit mass conserved ($\mathbf{1}^\top g = 0$).

When training is on-policy ($y \sim p_\theta$), the expected push-up vector $\mathbb{E}_{y \sim p_\theta}[\delta_y] = p_\theta$ \emph{exactly matches} the push-down baseline $p_\theta$, so $\mathbb{E}_{p_\theta}[g_{\mathrm{REINFORCE}}] = \mathbf{0}$.
When training is off-policy ($y \sim q \neq p_\theta$), however, tokens arrive at rate $q$ while the baseline still pulls down at rate $p_\theta$, leaving a systematic imbalance $\mathbb{E}_{y \sim q}[\delta_y - p_\theta] = q - p_\theta \neq \mathbf{0}$.
Existing stabilizers each restore balance from one extreme:
\begin{itemize}
\item \textbf{Importance sampling (IS)} rescales the push-up by $w(y) = p_\theta(y)/q(y)$ so that the expected push-up $\mathbb{E}_{y \sim q}[w(y)\delta_y] = p_\theta$ again matches the learner baseline $p_\theta$.
\item \textbf{Score centering (SC)} leaves the weight at $w(y) = 1$ (so the expected push-up remains $q$) and instead moves the push-down baseline to $m = q$.
\end{itemize}
This immediately suggests a third option: \emph{meet in the middle}.
Suppose we weight each sampled token by any $w(y) \ge 0$ and pull down against any baseline distribution $m \in \Delta(\mathcal{V})$, forming $g(y) = w(y)(\delta_y - m)$.
Under $y \sim q$, the expected push-up vector is the weighted rollout measure $\Phi(v) \triangleq q(v)w(v)$, while the expected push-down vector is $\mathbb{E}_q[w]\,m = Z_\Phi m$, where $Z_\Phi \triangleq \sum_v \Phi(v)$.
Therefore, the tug-of-war balances identically if and only if the push-down baseline $m$ equals the normalized effective measure $\Phi / Z_\Phi$.

\subsection{The Bridge-Distribution Master Equation}

Formalizing this tug-of-war gives three elementary axioms on a single-token update direction $g(y; p_\theta, q) \in \mathbb{R}^V$ (so that $-A\,g(y)$ contributes to the logit gradient):
(1)~\textbf{Logit-shift invariance} ($\mathbf{1}^\top g = 0$, matching softmax's invariance to constant logit shifts);
(2)~\textbf{Baseline-shift invariance} ($\mathbb{E}_{y \sim q}[g(y)] = \mathbf{0}$ for all $p_\theta, q \in \Delta(\mathcal{V})$, ensuring any prefix-conditioned advantage shift $A \mapsto A + b(h)$ leaves $\mathbb{E}_{y\sim q}[-A\,g(y) \mid h]$ unchanged); and
(3)~\textbf{On-policy consistency} (when $p_\theta = q = p$, $g(y; p, p) = c\,(\delta_y - p)$ for some $c > 0$).

\begin{theorem}[Bridge-Distribution Master Equation]
\label{thm:master}
Let $g(y) = w(y)(\delta_y - m)$ be any weighted-and-centered logit update with $w(y) \ge 0$, $\mathbb{E}_{y \sim q}[w(y)] > 0$, and $\mathbf{1}^\top m = 1$.
Then $g$ satisfies Axioms~1 and~2 for all $p_\theta, q \in \Delta(\mathcal{V})$ if and only if there exists a nonnegative measure $\Phi(p_\theta, q) \in \mathbb{R}_{\ge 0}^V$ with $\operatorname{supp}(\Phi) \subseteq \operatorname{supp}(q)$ and $Z_\Phi \triangleq \sum_{v \in \mathcal{V}} \Phi(v) > 0$ such that
\begin{equation}
\label{eq:master}
g_\Phi(y) = \underbrace{\frac{\big[\Phi(p_\theta, q)\big]_y}{q(y)}}_{w_\Phi(y)} \left(\delta_y - \underbrace{\frac{\Phi(p_\theta, q)}{Z_\Phi}}_{m_\Phi}\right).
\end{equation}
Furthermore, $g_\Phi$ satisfies Axiom~3 if and only if $\Phi(p, p) \propto p$.
\end{theorem}

The proof follows immediately from the push-up / push-down identity $\mathbb{E}_{y\sim q}[w(y)(\delta_y - m)] = \Phi - Z_\Phi m = \mathbf{0}$ (full proof in \cref{app:proofs}).

\begin{table}[t]
\caption{Unification of weighted-and-centered single-token off-policy updates via \cref{eq:master}. Here $\Delta_y = \log(p_\theta(y)/q(y))$ and $\sigma$ is the logistic sigmoid.}
\label{tab:bridge-spectrum}
\vskip 0.05in
\begin{center}
\resizebox{\columnwidth}{!}{%
\begin{tabular}{@{}llll@{}}
\toprule
Bridge $\Phi(p_\theta, q)$ & Weight $w_\Phi(y)$ & Baseline $m_\Phi$ & Method / Geometry \\
\midrule
$p_\theta$ & $p_\theta(y)/q(y)$ & $p_\theta$ & Unclipped IS \\
$q$ & $1$ & $q$ & Score Centering \\
$\min(p_\theta, Cq)$ & $\min(p_\theta/q, C)$ & $\propto \min(p_\theta, Cq)$ & Centered Clipped IS \\
$\frac{2 p_\theta q}{p_\theta + q}$ & $2\sigma(\Delta_y)$ & $\propto \frac{2 p_\theta q}{p_\theta + q}$ & Harmonic / Barker \\
$p_\theta^\gamma q^{1-\gamma}$ & $(p_\theta(y)/q(y))^\gamma$ & $\propto p_\theta^\gamma q^{1-\gamma}$ & $\gamma$-Geometric Bridge \\
\bottomrule
\end{tabular}%
}
\end{center}
\vskip -0.1in
\end{table}

\cref{tab:bridge-spectrum} illustrates how standard off-policy estimators correspond to different choices of the nonnegative measure $\Phi(p_\theta, q)$ (cf.\ centered weighted scores in \citealp{marek2026scorecentering}, App.~A.2).
While \cref{thm:master} permits any measure supported on $\operatorname{supp}(q)$, choosing an interpolating family such as the $\gamma$-geometric (R\'enyi) bridge $\Phi_\gamma = p_\theta^\gamma q^{1-\gamma}$ ($\gamma \in [0, 1]$) spans smoothly from Score Centering ($\gamma = 0$), through the Hellinger geometric mean $\Phi_{0.5} = \sqrt{p_\theta q}$ ($\gamma = 0.5$), to exact on-policy IS ($\gamma = 1$).

\subsection{Two Structural Corollaries}

The weight--baseline lock of \cref{thm:master} yields two immediate structural consequences.

\begin{corollary}[Weight--Baseline Mismatch in Clipped IS]
\label{cor:clipped-is}
Let $w'(y) \ge 0$ be any clipped, truncated, or masked importance weight paired with the learner baseline $m = p_\theta$, and define $\Phi'(y) \triangleq q(y)w'(y)$ with $Z_{\Phi'} = \sum_v \Phi'(v)$.
Then $\mathbb{E}_{y \sim q}[w'(y)(\delta_y - p_\theta)] = \Phi' - Z_{\Phi'} p_\theta$, which vanishes if and only if $\Phi' \propto p_\theta$.
\end{corollary}

In words, clipping or masking $w(y)$ alters the effective push-up measure from $p_\theta$ to $\Phi'$, but leaving the push-down baseline at $p_\theta$ breaks \cref{eq:master} and reintroduces baseline-shift drift; under persistent negative-advantage skew, this residual drift accumulates across updates.

\begin{corollary}[Scale-Normalized Weight--Baseline Trade-Off]
\label{cor:conservation}
Suppose $g_\Phi$ satisfies \cref{thm:master} with unit expected weight normalization $\mathbb{E}_{y \sim q}[w_\Phi(y)] = Z_\Phi = 1$ (so $\Phi = m_\Phi \in \Delta(\mathcal{V})$).
(a)~If $m_\Phi = p_\theta$ (no dependence on $q$), then $w_\Phi(y) = p_\theta(y)/q(y)$ is unbounded as $\inf_{v \in \operatorname{supp}(p_\theta)} q(v)/p_\theta(v) \to 0$.
(b)~Conversely, if $\sup_{y, p_\theta, q} w_\Phi(y) \le C$, then $m_\Phi(v) \le C q(v)$ for all $v \in \mathcal{V}$, so $m_\Phi$ necessarily depends on $q$ across $\mathcal{V}$.
\end{corollary}

The unit-scale normalization $Z_\Phi = 1$ rules out trivial global downscaling (e.g., $\Phi = (\min_v \frac{q(v)}{p_\theta(v)})\,p_\theta$, which keeps $m_\Phi = p_\theta$ and $w_\Phi \le 1$ only by collapsing $\mathbb{E}_q[w_\Phi] \to 0$; \cref{app:proofs}).
Thus, non-degenerate, bounded, shift-invariant updates necessarily require a $q$-dependent baseline $m_\Phi$---which we next realize without full distributions or Top-$K$ tables using just $M$ shadow draws from $q$.

%% file: sections/03_method.tex
\section{Self-Normalized Shadow Bridge (\texttt{SN-Bridge})}
\label{sec:method}

\input{figures/fig_bridge_geometry}

\subsection{Algorithm Formulation}

Evaluating the $\gamma$-geometric bridge \cref{eq:master} ($\Phi_\gamma = p_\theta^\gamma q^{1-\gamma}$) directly requires summing $p_\theta(v)^\gamma q(v)^{1-\gamma}$ over the entire vocabulary, and $(p_\theta(y)/q(y))^\gamma$ remains unbounded for $\gamma > 0$.
\texttt{SN-Bridge} avoids both issues by drawing $M$ independent \emph{shadow tokens} $X_1, \dots, X_M \sim q(\cdot \mid h_t)$ alongside the emitted token $X_0 = y_t$ and jointly self-normalizing the bridge weights and empirical baseline locally across those $M{+}1$ exchangeable draws.

Concretely, at each token position $t$ with prefix $h_t$, behavior distribution $q(\cdot \mid h_t)$, learner logits $z \in \mathbb{R}^V$, and prompt-local advantage $A(X_0)$:

\paragraph{Rollout Side.}
Alongside the emitted trajectory token $X_0 = y_t \sim q(\cdot \mid h_t)$, the sampler draws $M \ge 1$ independent \emph{shadow tokens} from the exact same distribution:
\begin{equation}
\label{eq:shadow-draw}
X_1, \dots, X_M \stackrel{\text{i.i.d.}}{\sim} q(\cdot \mid h_t),
\end{equation}
and transmits only the $M$ token IDs $(X_1, \dots, X_M)$ plus scalar relative log-probabilities $\Delta_k^q = \log q(X_k) - \log q(X_0)$ ($512$ bits/token at $M{=}8$, $4\times$ smaller than Top-32).

\paragraph{Learner Side.}
Form the exchangeable $(M{+}1)$-tuple $S = (X_0, X_1, \dots, X_M)$.
Given bridge temperature $\gamma \in [0, 1]$, we compute local $(M{+}1)$-way self-normalized weights exclusively over $\{z_{X_k}\}_{k=0}^M$:
\begin{align}
\label{eq:alpha}
\alpha_k^{(\gamma)}
&= \operatorname{softmax}_{k=0}^{M}\!\Big(\gamma\big(z_{X_k} - \log q(X_k)\big)\Big) \nonumber \\
&= \frac{\big(p_\theta(X_k)/q(X_k)\big)^\gamma}{\sum_{j=0}^{M}\big(p_\theta(X_j)/q(X_j)\big)^\gamma} \in (0, 1).
\end{align}
Setting $c_M \triangleq \frac{(M+1)^2}{M}$ to normalize on-policy step size to $1$ and denoting stop-gradient by $\operatorname{sg}[\cdot]$, the \texttt{SN-Bridge}($\gamma$) surrogate loss is
\begin{align}
\label{eq:loss}
\ell_{\mathrm{SNB}}(S)
&= -A(X_0)\,\operatorname{sg}\!\big[c_M\alpha_0^{(\gamma)}\big] \nonumber \\
&\quad \times \Big(z_{X_0} - \sum_{k=0}^{M}\operatorname{sg}\!\big[\alpha_k^{(\gamma)}\big] z_{X_k}\Big).
\end{align}
Differentiating \cref{eq:loss} with respect to $z \in \mathbb{R}^V$ yields a sparse semi-gradient with an antisymmetric pairwise decomposition:
\begin{align}
g_{\mathrm{SNB}}(S) &= -A(X_0)\,c_M\,\alpha_0^{(\gamma)}\!\Big(\delta_{X_0} - \sum_{k=0}^{M}\alpha_k^{(\gamma)}\delta_{X_k}\Big) \nonumber \\
&= -A(X_0)\,c_M \sum_{k=1}^{M} \alpha_0^{(\gamma)}\alpha_k^{(\gamma)}\big(\delta_{X_0} - \delta_{X_k}\big).
\label{eq:grad}
\end{align}
Thus a single implementation spans Monte Carlo Score Centering ($\gamma{=}0$), the Hellinger geometric bridge \texttt{SN-Bridge} ($\gamma{=}0.5$), and clip-free \texttt{SN-IS} ($\gamma{=}1.0$).
\cref{alg:sn-bridge} details the complete rollout and tensor-parallel (TP) sparse learner update.

\begin{algorithm}[t]
\caption{\texttt{SN-Bridge}($\gamma$) Rollout and Learner Update}
\label{alg:sn-bridge}
\begin{algorithmic}[1]
\STATE \textbf{Input:} Shadow count $M$, bridge temperature $\gamma \in [0,1]$.
\STATE \textbf{Rollout ($q$):} At each step $t$, sample $X_0 = y_t \sim q(\cdot \mid h_t)$ and $X_1, \dots, X_M \stackrel{\text{i.i.d.}}{\sim} q(\cdot \mid h_t)$; store $(X_{1:M}, \Delta_{1:M}^q)$ where $\Delta_k^q = \log q(X_k) - \log q(X_0)$.
\STATE \textbf{Learner (TP-sharded $z \in \mathbb{R}^{N \times V_{\mathrm{shard}}}$):}
\STATE Compute prompt-local GRPO advantages $A$.
\STATE Gather $\{z_{X_k}\}_{k=0}^M$ across TP shards (\texttt{no\_grad}).
\STATE $\alpha^{(\gamma)} \gets \operatorname{softmax}_{k=0}^M(\gamma(z_{X_k} - \Delta_k^q))$ with $\Delta_0^q = 0$.
\STATE $w_k \gets -c_M \alpha_0^{(\gamma)} \alpha_k^{(\gamma)}$ ($k \ge 1$), $w_0 \gets -\sum_{k=1}^M w_k$, $c_M = \frac{(M+1)^2}{M}$.
\STATE Forward: $s \gets \sum_{k=0}^M w_k z_{X_k}$ (local gather + $1$ scalar TP \texttt{all\_reduce}).
\STATE Loss: $\mathcal{L} \gets \operatorname{token\text{-}mean}(-A \cdot s)$ (zero-masked where $A = 0$).
\STATE Backward: local \texttt{scatter\_add\_} on $z_{\mathrm{shard}}$ ($0$ TP collectives).
\end{algorithmic}
\end{algorithm}

\subsection{Core Theoretical Properties}

For every $\gamma > 0$, coupling $\alpha_0^{(\gamma)}$ with the empirical baseline $\sum_k \alpha_k^{(\gamma)}\delta_{X_k}$ yields not merely a semi-gradient, but the \emph{exact} logit gradient of a sample-level selection objective.

\begin{proposition}[Exact Sampled-Selection Objective]
\label{prop:exact-obj}
For fixed $q$, sample $S = (X_0, \dots, X_M)$, stop-gradient advantage $A(X_0)$, and any $\gamma \in (0, 1]$,
\begin{equation}
\label{eq:exact-obj}
g_{\mathrm{SNB}}(S) = \nabla_z\!\left[-\frac{c_M}{\gamma}\,A(X_0)\,\alpha_0^{(\gamma)}(S; z)\right].
\end{equation}
Shifting by the constant $\frac{1}{M+1}$ and taking $\gamma \to 0^+$ recovers exact Monte Carlo Score Centering $-A(X_0)\big(\delta_{X_0} - \frac{1}{M}\sum_{k=1}^M \delta_{X_k}\big)$.
\end{proposition}

Locally at each prefix, \texttt{SN-Bridge} maximizes the advantage-weighted conditional probability $\alpha_0^{(\gamma)}$ of selecting $X_0$ over $M$ i.i.d.\ competitors $X_{1:M} \sim q$ under $(p_\theta/q)^\gamma$.

\begin{theorem}[Exact Finite-$M$ Baseline-Shift Invariance and Pairwise Signal]
\label{thm:zero-drift}
For every finite $M \ge 1$, $\gamma \in [0, 1]$, and arbitrary $p_\theta, q \in \Delta(\mathcal{V})$, let $S = (X_0, \dots, X_M)$ be exchangeable with marginal $q$, and write $g_{\mathrm{SNB}}(S) = -A(X_0)\,G(S)$.
(a)~$\mathbb{E}_{S}[G(S)] = \mathbf{0}$, so any prefix-conditioned shift $b(h)$ independent of $X_0$ satisfies $\mathbb{E}_{S}[(A(X_0) + b(h))\,G(S) \mid h] = \mathbb{E}_{S}[A(X_0)\,G(S) \mid h]$, and $G(S)$ is supported strictly inside $\operatorname{supp}(q)$ a.s.
(b)~Treating $A(v)$ as the prefix-conditioned token advantage, exchangeability gives the symmetric pairwise representation
\begin{equation}
\label{eq:pairwise-signal}
\begin{aligned}
\mathbb{E}_{S}\!\big[g_{\mathrm{SNB}}(S)\big]
&= -\frac{c_M}{2}\sum_{k=1}^{M}\mathbb{E}_{S}\!\Big[\alpha_0^{(\gamma)}\alpha_k^{(\gamma)} \\
&\qquad\quad\cdot\big(A(X_0) - A(X_k)\big)\big(\delta_{X_0} - \delta_{X_k}\big)\Big].
\end{aligned}
\end{equation}
\end{theorem}

\cref{eq:pairwise-signal} shows why \texttt{SN-Bridge} learns cleanly without rolling out shadow continuations: updates are driven by pairwise advantage differences $A(X_0)-A(X_k)$ weighted by $\alpha_0^{(\gamma)}\alpha_k^{(\gamma)}$, vanishing for any constant shift $A\equiv b(h)$.
\cref{thm:zero-drift} establishes exact finite-$M$ baseline-shift invariance, rather than unbiasedness for $\nabla_\theta J(\theta)$ under off-policy sampling (where finite-$M$ normalization and $\gamma < 1$ introduce target bias).

\begin{proposition}[Bounded Per-Token Logit Update]
\label{prop:bounded}
For all $M \ge 1$, $\gamma \in [0, 1]$, and $p_\theta, q \in \Delta(\mathcal{V})$,
\begin{equation}
\label{eq:l1-bound}
\|g_{\mathrm{SNB}}(S)\|_1 \le 2|A|\,c_M\,\alpha_0^{(\gamma)}\big(1 - \alpha_0^{(\gamma)}\big) \le \frac{(M+1)^2}{2M}\,|A|.
\end{equation}
Under the typical-shadow approximation $r_k \triangleq p_\theta(X_k)/q(X_k) \approx 1$ ($k \ge 1$), the effective logit weight on token $X_0$ with ratio $r_0$ is
\begin{equation}
\label{eq:weff}
w_{\mathrm{eff}}(r_0) \triangleq c_M\,\alpha_0^{(\gamma)}\big(1 - \alpha_0^{(\gamma)}\big) \approx \frac{(M+1)^2\,r_0^\gamma}{\big(r_0^\gamma + M\big)^2}.
\end{equation}
\end{proposition}

\cref{eq:l1-bound} uniformly bounds the per-token logit update independent of extreme density ratios.
Under the typical-shadow approximation (\cref{fig:bridge-geometry}), $w_{\mathrm{eff}}(1){=}1$ (with $w_{\mathrm{eff}}\equiv 1$ at $\gamma{=}0$), and for $\gamma > 0$ it vanishes as $O(r_0^\gamma)$ for $r_0 \to 0$ and $O(r_0^{-\gamma})$ for $r_0 \to \infty$, peaking at $r_0^* = M^{1/\gamma}$ with ceiling $\frac{(M+1)^2}{4M}$.

\begin{proposition}[Loss-Path $\log Z(z)$ Cancellation and Calibration]
\label{prop:double-cancel}
(a)~The log-partition function $\log Z(z)$ cancels identically in both \cref{eq:alpha} and \cref{eq:loss}, eliminating full-vocabulary $\exp/\operatorname{logsumexp}$ and backward TP collectives in the loss path.
(b)~Under \cref{thm:zero-drift}, for all $M \ge 1$, $\gamma \in [0, 1]$, and arbitrary $p_\theta, q$,
\begin{equation}
\label{eq:calibration}
\mathbb{E}_{S}\!\left[(M+1)\,\alpha_0^{(\gamma)}\right] \equiv 1.
\end{equation}
\end{proposition}

\begin{theorem}[Asymptotic Convergence to the $\gamma$-Bridge]
\label{thm:asymptotic}
If $\operatorname{supp}(p_\theta) \subseteq \operatorname{supp}(q)$ and $Z_{\Phi_\gamma} = \mathbb{E}_q[(p_\theta/q)^\gamma] < \infty$, then for i.i.d.\ shadow draws $X_1, \dots, X_M \sim q$ independent of $X_0$, as $M \to \infty$,
\begin{equation}
g_{\mathrm{SNB}}(S) \xrightarrow{\mathrm{a.s.}} -\frac{A(X_0)}{Z_{\Phi_\gamma}}\,g_{\Phi_\gamma}(X_0).
\end{equation}
\end{theorem}

Proofs of all results in \cref{sec:method} appear in \cref{app:proofs}.

\subsection{Bias--Variance Trade-Off and Shadow Sampling}
\label{sec:phase-sampling}

\paragraph{Role of $\gamma$ and $M$.}
Qualitatively, $\gamma \in [0, 1]$ trades stale anchoring ($\gamma{=}0$, $w_{\mathrm{eff}} \equiv 1$, minimum ratio variance) against heavy-tailed ratio noise and a narrower typical-shadow peak $r_0^* = M^{1/\gamma}$ as $\gamma \to 1$.
Thus $\gamma{=}0.5$ provides a balanced default under large mismatch, while $M$ trades $O(1/M)$ baseline variance against the logit-update ceiling $\frac{(M+1)^2}{4M}$ (\cref{fig:bridge-m-ceiling}, \cref{app:unified-4b-abl}).

\paragraph{Why Coupled Stratification Backfires.}
For the normalized $\gamma{=}0$ direction $G = \delta_{X_0} - \bar{\delta}_{X_{1:M}}$ ($\bar{\delta}_{X_{1:M}} \triangleq \frac{1}{M}\sum_{k=1}^M \delta_{X_k}$), circularly coupling $X_0$ with $X_{1:M}$ (\texttt{cond\_strat}) forbids collisions on rare tokens $q(v) \le \frac{1}{M+1}$, making $\operatorname{Cov}(\delta_{X_0}, \bar{\delta}_{X_{1:M}})$ negative and strictly inflating variance over i.i.d.\ draws:
\begin{equation}
\label{eq:cov-flip}
\begin{aligned}
\operatorname{Var}_{\mathrm{circular}}(G_v)
&= \bigl(1 + \tfrac{1}{M}\bigr)q(v) \\
&> \bigl(1 + \tfrac{1}{M}\bigr)q(v)\bigl(1 - q(v)\bigr) = \operatorname{Var}_{\mathrm{iid}}(G_v)
\end{aligned}
\end{equation}
(\cref{app:proofs}). Empirically (\cref{sec:exp-ablations}), this degradation persists for $\gamma > 0$, making plain i.i.d.\ sampling (\cref{eq:shadow-draw}) both simpler and better-behaved.

%% file: figures/fig_bridge_geometry.tex
\begin{figure*}[t]
\centering
\begin{subfigure}[t]{0.48\textwidth}
\centering
\includegraphics[width=\linewidth]{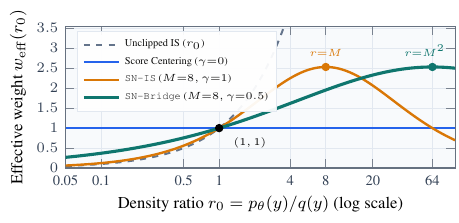}
\caption{Varying $\gamma$ at $M{=}8$ (typical shadow $r_{1:M}{=}1$).}
\label{fig:bridge-weight}
\end{subfigure}
\hfill
\begin{subfigure}[t]{0.48\textwidth}
\centering
\includegraphics[width=\linewidth]{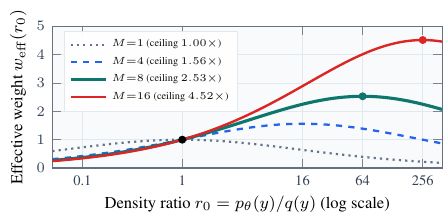}
\caption{Varying $M$ at $\gamma{=}0.5$ (ceiling $\frac{(M+1)^2}{4M}$).}
\label{fig:bridge-m-ceiling}
\end{subfigure}
\caption{Typical-shadow response $w_{\mathrm{eff}}(r_0) = \frac{(M+1)^2 r_0^\gamma}{(r_0^\gamma + M)^2}$ (\cref{prop:bounded}) calibrated at $w_{\mathrm{eff}}(1){=}1$. (a)~At $M{=}8$, local self-normalization damps both tiny ratios ($r_0\!\ll\!1$) and extreme outliers ($r_0\!\gg\!M^{1/\gamma}$), with $\gamma{=}0.5$ widening the peak from $r_0{=}M$ to $r_0{=}M^2$. (b)~At $\gamma{=}0.5$, increasing $M$ relaxes the implicit logit-update ceiling linearly ($\frac{(M+1)^2}{4M}: 1.00\times \to 4.52\times$), trading off $O(1/M)$ variance reduction against weaker outlier damping (\cref{app:unified-4b-abl}).}
\label{fig:bridge-geometry}
\vskip -0.08in
\end{figure*}

%% file: sections/04_experiments.tex
\section{Experiments}
\label{sec:experiments}

We evaluate \texttt{SN-Bridge} to answer three questions:
\textbf{(Q1)}~Does \texttt{SN-Bridge} ($\gamma{=}0.5$) improve stability and reasoning accuracy over clipped IS and Top-32 Score Centering under identical high-staleness asynchronous settings on dense 4B and sparse 30B MoE models?
\textbf{(Q2)}~How sensitive is \texttt{SN-Bridge} to the bridge temperature $\gamma$, shadow count $M$, and shadow-sampling coupling (\cref{eq:cov-flip})?
\textbf{(Q3)}~Does \texttt{SN-Bridge} preserve exact self-calibration (\cref{eq:calibration}) while reducing rollout metadata and loss-path learner overhead?

\subsection{Experimental Setup}

All experiments run on decoupled asynchronous clusters (\texttt{separate\_async} in \texttt{verl}; \citealp{sheng2024hybridflow}) pairing \texttt{BF16} Megatron-LM learners \citep{shoeybi2019megatron} with low-bit quantized SGLang rollout engines \citep{zheng2024sglang} (\texttt{FP8} weights/activations and \texttt{NVFP4} KV cache), leaving upstream \texttt{verl} unmodified.
All runs use prompt-local GRPO advantages ($n{=}8$ rollouts/prompt), token-mean aggregation, no KL or entropy penalty, AdamW (weight decay $0.1$), and $768$ mini-batch updates (full hyperparameters in \cref{app:hyperparams}).

\paragraph{Unified Dense 4B and MoE 30B Protocol.}
We evaluate Dense 4B (\texttt{Qwen3-4B-Base}; \citealp{yang2025qwen3}, $16\times$RTX~5090) and MoE 30B (\texttt{Qwen3-30B-A3B-Base}, $30.5\text{B}/3.3\text{B}$ active, 128 experts top-8, Rollout Router Replay \citealp{ma2025r3} \emph{disabled}, $32\times$RTX~5090) under the \textbf{exact same} protocol: \texttt{DAPO-12288/Val-128} \citep{yu2025dapo}, $8192$ response budget, $16$ prompts/update ($512$/sync), \texttt{sync=32} with \texttt{warmup=1} (lag \textbf{32--63}), $768$ updates, and \texttt{SN-Bridge} ($M{=}8, \gamma{=}0.5$), with constant LR scaled by model size ($1{\times}10^{-6}$ on 4B, $2{\times}10^{-6}$ on 30B).
Both scales compare \textbf{GRPO+ICEPOP} \citep{ling2025icepop}, \textbf{Score Centering (Top-32)} \citep{marek2026scorecentering}, and \textbf{\texttt{SN-Bridge}} ($M{=}8, \gamma{=}0.5$).

\paragraph{Downstream Evaluation.}
We evaluate base and step-768 checkpoints identically on both scales via BF16 SGLang and EvalScope (\texttt{temperature=0.6}, \texttt{top\_p=0.95}, \texttt{max\_tokens=8192}) on \texttt{MATH-500} (\texttt{avg@4}; \citealp{hendrycks2021math,lightman2024math500}), \texttt{AMC 22--24} (\texttt{avg@8}), and \texttt{AIME 24/25/26}, \texttt{HMMT 25/26} (\texttt{avg@16}), with \texttt{pass@k} in \cref{app:ablations}.

\input{figures/fig_4b_high_staleness}

\subsection{Main Results: High-Staleness Dense 4B and MoE 30B (Q1)}
\label{sec:exp-main}

\cref{tab:main-results} reports held-out downstream accuracy (\texttt{avg@k}) across all seven benchmarks, paired with training \texttt{Val-128}, reward, and $\mathrm{ppo\_kl}$ curves in \cref{fig:4b-high-staleness,fig:30b-moe} (full training summaries and \texttt{pass@k} appear in \cref{tab:app-train-summary,tab:app-passk}).

\begin{table*}[t]
\caption{Downstream accuracy (\texttt{avg@k}, \%, BF16 SGLang, \texttt{max\_tokens=8192}; \texttt{MATH-500} @4, \texttt{AMC} @8, \texttt{AIME}/\texttt{HMMT} @16) at step 768 (\texttt{sync=32}, lag 32--63, no R3 on 30B; \texttt{pass@k} in \cref{tab:app-passk}).}
\label{tab:main-results}
\vskip 0.02in
\begin{center}
\renewcommand{\arraystretch}{0.93}
\resizebox{0.92\textwidth}{!}{%
\begin{tabular}{@{}lcccccccc@{}}
\toprule
Method & \texttt{MATH-500} & \texttt{AMC 22--24} & \texttt{AIME24} & \texttt{AIME25} & \texttt{AIME26} & \texttt{HMMT25} & \texttt{HMMT26} & \textbf{Avg.} \\
\midrule
\multicolumn{9}{@{}l}{\textit{Dense 4B: \texttt{Qwen3-4B-Base} (max response $8192$, $\text{lr}{=}1\times 10^{-6}$, 16$\times$RTX~5090)}} \\
Base & $67.45$ & $33.96$ & $8.54$ & $6.88$ & $7.50$ & $1.88$ & $3.79$ & $18.57$ \\
GRPO + ICEPOP (3-policy) & $80.30$ & $45.80$ & $16.25$ & $14.79$ & $14.38$ & $5.21$ & $8.71$ & $26.49$ \\
Score Centering (Top-32) & $84.55$ & $55.32$ & $\mathbf{23.96}$ & $18.12$ & $14.58$ & $\mathbf{9.79}$ & $\mathbf{15.91}$ & $31.75$ \\
\texttt{SN-Bridge} ($M{=}8, \gamma{=}0.5$, ours) & $\mathbf{85.70}$ & $\mathbf{56.72}$ & $20.62$ & $\mathbf{21.88}$ & $\mathbf{20.83}$ & $8.33$ & $14.77$ & $\mathbf{32.69}$ \\
\midrule
\multicolumn{9}{@{}l}{\textit{MoE 30B: \texttt{Qwen3-30B-A3B-Base} (\textbf{no R3 replay}, max response $8192$, $\text{lr}{=}2\times 10^{-6}$, 32$\times$RTX~5090)}} \\
Base & $75.50$ & $45.34$ & $16.25$ & $8.12$ & $8.96$ & $1.67$ & $5.87$ & $23.10$ \\
GRPO + ICEPOP (3-policy) & $79.05$ & $46.92$ & $19.58$ & $16.46$ & $15.21$ & $5.83$ & $7.58$ & $27.23$ \\
Score Centering (Top-32) & $84.30$ & $58.96$ & $26.25$ & $17.08$ & $13.54$ & $3.33$ & $11.17$ & $30.66$ \\
\texttt{SN-Bridge} ($M{=}8, \gamma{=}0.5$, ours) & $\mathbf{88.35}$ & $\mathbf{71.27}$ & $\mathbf{32.29}$ & $\mathbf{24.79}$ & $\mathbf{28.33}$ & $\mathbf{12.71}$ & $\mathbf{17.42}$ & $\mathbf{39.31}$ \\
\bottomrule
\end{tabular}%
}
\end{center}
\vskip -0.15in
\end{table*}

\paragraph{Training Dynamics (\cref{fig:4b-high-staleness,fig:30b-moe}).}
On Dense 4B, \texttt{GRPO+ICEPOP} stalls early ($30.78\%$ \texttt{Last-5}), whereas both shift-invariant methods learn steadily at low KL ($\approx 0.024$), with \texttt{SN-Bridge} peaking at $50.00\%$ ($44.53\%$ \texttt{Last-5}, $0.466$ reward) versus Top-32 SC ($46.09\%$ peak, $41.41\%$ \texttt{Last-5}, $0.428$ reward).
On MoE 30B without R3, off-policy divergence intensifies: \texttt{GRPO+ICEPOP} collapses ($50.00\% \to 23.44\%$); Top-32 SC plateaus ($45.00\%$ \texttt{Last-5}, KL $0.158$ mean / $0.617$ max); \texttt{SN-Bridge} cuts KL by $4.9\times$ ($0.032$ mean, $0.078$ max) and climbs to $60.16\%$ peak ($55.47\%$ \texttt{Last-5}, $0.585$ reward).

\paragraph{Downstream Benchmarks (\cref{tab:main-results}).}
On Dense 4B (KL $\approx 0.024$), \texttt{SN-Bridge} ($32.69\%$ \texttt{avg@k}, $51.61\%$ \texttt{pass@k}) outperforms \texttt{GRPO+ICEPOP} ($26.49\%$, $+6.20$~pp) and edges out Top-32 SC ($31.75\%$, $+0.95$~pp) at $4\times$ less metadata.
On MoE 30B without R3, \texttt{SN-Bridge} reaches $39.31\%$ \texttt{avg@k} ($58.62\%$ \texttt{pass@k}, \cref{tab:app-passk}), outperforming Top-32 SC ($30.66\%$, $+8.65$~pp \texttt{avg@k} / $+13.62$~pp \texttt{pass@k}) and \texttt{GRPO+ICEPOP} ($27.23\%$, $+12.08$~pp \texttt{avg@k} / $+13.36$~pp \texttt{pass@k}) on all seven benchmarks.
Full ablations over shadow count $M$ and bridge temperature $\gamma$ (including $\gamma{=}0$ MC Score Centering on both 4B and 30B) appear in \cref{app:unified-4b-abl}.

\input{figures/fig_30b_moe}

\subsection{Ablations and Mechanism Validation (Q2)}
\label{sec:exp-ablations}

\cref{tab:ablations} probes high-divergence stress (\texttt{DAPO-12288}, \texttt{sync=32}, 4K, $\text{lr}{=}2{\times}10^{-6}$, where Plain GRPO collapses to $2.34\%$) and shadow-sampling coupling (\cref{eq:cov-flip}); full $M$ and $\gamma$ ablations across 4B and 30B appear in \cref{app:unified-4b-abl}.
Under high-divergence stress, \texttt{SN-Bridge} ($\gamma{=}0.5$) outperforms both Score Centering (Top-32, which spikes to KL $6.38$) and \texttt{SN-IS} ($\gamma{=}1.0$, which degrades to $4.69\%$ late in training).
Coupled circular stratification (\texttt{cond\_strat}, \cref{eq:cov-flip}) inflates grad norm $+18\%$ and KL $+23\%$ while lowering accuracy ($75.35\% \to 74.31\%$, final $79.69\% \to 71.09\%$).

\begin{table}[t]
\caption{Controlled 4B mechanism checks under high-divergence stress and shadow-sampling coupling (full $M$ and $\gamma$ ablations in \cref{app:unified-4b-abl}).}
\label{tab:ablations}
\vskip 0.05in
\begin{center}
\resizebox{\columnwidth}{!}{%
\begin{tabular}{@{}llccc@{}}
\toprule
Variant & Regime & Window & Final & $\mathrm{ppo\_kl}$ \\
\midrule
\multicolumn{5}{@{}l}{\textit{(a) High-divergence stress (\texttt{sync=32}, 4K, $\text{lr}{=}2{\times}10^{-6}$)}} \\
Score Centering (Top-32) & Stress & $22.56$ & $24.22$ & $0.587$ \\
\texttt{SN-Bridge} ($\gamma{=}0.5, M{=}8$) & Stress & $\mathbf{31.35}$ & $\mathbf{26.56}$ & $\mathbf{0.140}$ \\
\texttt{SN-IS} ($\gamma{=}1.0, M{=}8$) & Stress & $30.01$ & $4.69$ & $0.192$ \\
\midrule
\multicolumn{5}{@{}l}{\textit{(b) Shadow-sampling coupling (\texttt{sync=8}, \texttt{s80--96})}} \\
\texttt{SN-IS} (\texttt{iid} $\to$ \texttt{cond\_strat}) & Mild & $75.35\!\to\!74.31$ & $79.69\!\to\!71.09$ & $+23\%$ \\
\bottomrule
\end{tabular}%
}
\end{center}
\vskip -0.1in
\end{table}

\subsection{Calibration and Systems Overhead (Q3)}
\label{sec:exp-diagnostics}

Across 4B and 30B runs, the per-step mean of $(M{+}1)\alpha_0^{(\gamma)}$ matches \cref{prop:double-cancel}(b) over 768 steps: $0.99999$ (range $[0.9993, 1.0007]$) on 4B and $1.00001$ ($[0.9992, 1.0010]$) on 30B.
On 30B-A3B (\cref{tab:systems}), \texttt{SN-Bridge} cuts metadata $4\times$ below Top-32 SC ($512$ vs.\ $2048$ bits/tok), skips $\pi_{\mathrm{old}}$ recomputation ($0.06\,\text{s}$ vs.\ $7.44\,\text{s}$), and removes loss-path softmax and backward TP collectives; over 768 steps, it observes $9.4\%$ lower per-token update time ($0.0617$ vs.\ $0.0681\,\text{ms/tok}$, reflecting both sparse loss and longer rollouts), finishing in $5.19\,\text{h}$ step time with $32\%$ more tokens than SC ($4.32\,\text{h}$).

\begin{table}[tb]
\caption{Measured 30B-A3B metadata and learner timing ($V{=}151{,}936$, 32$\times$RTX~5090; LM-head forward unfused; Step is cumulative training step time).}
\label{tab:systems}
\vskip 0.05in
\begin{center}
\resizebox{\columnwidth}{!}{%
\begin{tabular}{@{}lcccccc@{}}
\toprule
Method & Bits/tok & Loss Softmax & Loss Bwd TP & $\pi_{\mathrm{old}}$ & Upd (ms/tok) & Step (h) \\
\midrule
GRPO + ICEPOP & $32$ & Yes & Yes & $7.44\,\text{s}$ & $0.0680$ & $5.24$ \\
Score Centering (Top-32) & $2048$ & Yes & Yes & $0.06\,\text{s}$ & $0.0681$ & $4.32$ \\
\texttt{SN-Bridge} ($M{=}8$) & $512$ & \textbf{No} & \textbf{0} & $\mathbf{0.06\,\text{s}}$ & $\mathbf{0.0617}$ & $5.19$ \\
\bottomrule
\end{tabular}%
}
\end{center}
\vskip -0.1in
\end{table}

%% file: figures/fig_4b_high_staleness.tex
\begin{figure*}[t]
\centering
\begin{subfigure}[t]{0.32\textwidth}
\centering
\includegraphics[width=\linewidth]{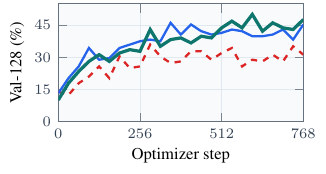}
\caption{Val-128 accuracy (\%).}
\label{fig:4b-val}
\end{subfigure}
\hfill
\begin{subfigure}[t]{0.32\textwidth}
\centering
\includegraphics[width=\linewidth]{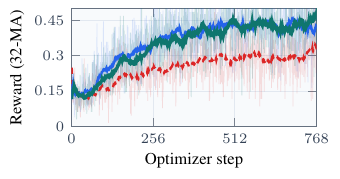}
\caption{Training reward.}
\label{fig:4b-rew}
\end{subfigure}
\hfill
\begin{subfigure}[t]{0.32\textwidth}
\centering
\includegraphics[width=\linewidth]{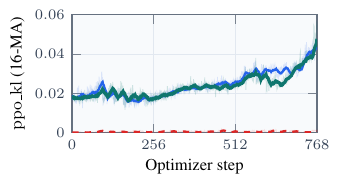}
\caption{Off-policy $\mathrm{actor/ppo\_kl}$.}
\label{fig:4b-kl}
\end{subfigure}

\vspace{2pt}
\includegraphics[width=0.58\textwidth]{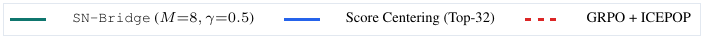}
\caption{Dense 4B high-staleness benchmark (\texttt{Qwen3-4B-Base}, 8K CoT, \texttt{sync=32}, lag 32--63, $\text{lr}{=}1{\times}10^{-6}$). \texttt{GRPO+ICEPOP} stalls early ($30.78\%$ \texttt{Last-5}); both shift-invariant methods learn stably at low KL ($\approx 0.024$), with \texttt{SN-Bridge} ($M{=}8, \gamma{=}0.5$) peaking at $50.00\%$ ($44.53\%$ \texttt{Last-5}, $0.466$ reward) versus Top-32 SC ($46.09\%$ peak, $41.41\%$ \texttt{Last-5}). In (c), $\mathrm{ppo\_kl}$ is against $\pi_{\mathrm{old}}$ for ICEPOP and against $q$ for SC/\texttt{SN-Bridge}.}
\label{fig:4b-high-staleness}
\vskip -0.1in
\end{figure*}

%% file: figures/fig_30b_moe.tex
\begin{figure*}[t]
\centering
\begin{subfigure}[t]{0.32\textwidth}
\centering
\includegraphics[width=\linewidth]{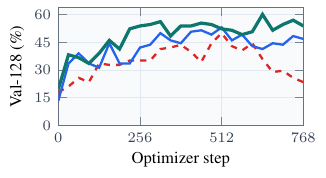}
\caption{Val-128 accuracy (\%).}
\label{fig:30b-val}
\end{subfigure}
\hfill
\begin{subfigure}[t]{0.32\textwidth}
\centering
\includegraphics[width=\linewidth]{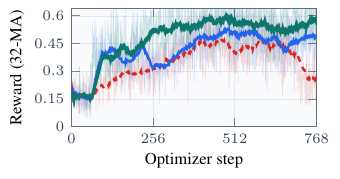}
\caption{Training reward.}
\label{fig:30b-rew}
\end{subfigure}
\hfill
\begin{subfigure}[t]{0.32\textwidth}
\centering
\includegraphics[width=\linewidth]{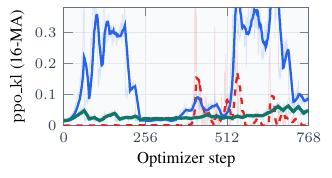}
\caption{Off-policy $\mathrm{actor/ppo\_kl}$.}
\label{fig:30b-kl}
\end{subfigure}

\vspace{2pt}
\includegraphics[width=0.58\textwidth]{figures/fig_legend_3curves.pdf}
\caption{MoE 30B-A3B without R3 (8K CoT, \texttt{sync=32}, lag 32--63, 32$\times$RTX~5090). \texttt{GRPO+ICEPOP} collapses ($50.00\%{\to}23.44\%$); Top-32 SC plateaus ($45.00\%$ \texttt{Last-5}, KL $0.158$); \texttt{SN-Bridge} ($M{=}8, \gamma{=}0.5$) cuts KL $4.9\times$ to $0.032$ and reaches $60.16\%$ peak ($55.47\%$ \texttt{Last-5}, $0.585$ reward). In (c), $\mathrm{ppo\_kl}$ is vs.\ $\pi_{\mathrm{old}}$ (ICEPOP) or $q$ (SC/\texttt{SN-Bridge}).}
\label{fig:30b-moe}
\vskip -0.1in
\end{figure*}

%% file: sections/05_related_work.tex
\section{Related Work}
\label{sec:related}

\paragraph{Asynchronous RLVR and Training--Inference Mismatch.}
Large-scale RLVR \citep{openai2024o1,shao2024deepseekmath,deepseekai2025r1,yu2025dapo,yang2025qwen3,khatri2026scaling} pairs vLLM/SGLang \citep{kwon2023vllm,zheng2024sglang} with Megatron-LM/FSDP \citep{shoeybi2019megatron,zhao2023fsdp} via HybridFlow/verl, AReaL, PipelineRL, and single-rollout trainers \citep{sheng2024hybridflow,fu2025areal,piche2025pipelinerl,hou2026single}.
Engine differences, quantization, and staleness induce training--inference mismatch (TIM) \citep{yao2025mismatch,zhong2026diagnosing,yu2026rethinkingtim,li2026origintim,dong2026hacking}, addressed on the systems side by \texttt{FP16} \citep{qi2025fp16}, quantized stacks \citep{qiu2026fp8rl,xi2026jetrl,gu2026qarl}, or R3 \citep{ma2025r3}; \texttt{SN-Bridge} is purely algorithmic and complementary.

\paragraph{Importance Sampling and Negative-Advantage Dynamics.}
Standard off-policy stabilizers constrain ratios via trust regions \citep{schulman2015trpo} or clipped/truncated IS \citep{schulman2017ppo,ionides2008tis,shao2024deepseekmath}.
Because negative-advantage tokens dominate GRPO collapse \citep{liu2025drgrpo,deng2025neggrad,zhu2025negreinf}, recent work explores decoupled/masked clipping (DAPO, CISPO, ICEPOP; \citealp{yu2025dapo,minimax2025cispo,ling2025icepop}), sequence-level or soft-adaptive ratios (GSPO, SAPO, VESPO; \citealp{zheng2025gspo,gao2025sapo,shen2026vespo}), tapered REINFORCE \citep{leroux2025tapered}, and refined trust regions \citep{qi2026trustregion,ritter2026offpolicy}.
\cref{cor:clipped-is} explains this failure: modifying $w(y)$ with $m = p_\theta$ breaks shift invariance.

\paragraph{Score Centering, Transport, and Monte Carlo Estimators.}
Score Centering \citep{marek2026scorecentering} cancels shift drift additively (noting weighted scores in App.~A.2) while staying anchored to $q$; Regularized Score Centering \citep{bai2026regularizedsc} adds reverse-KL regularization and independent auxiliary sampling (§5.2) for MC centering.
Concurrently, EPRO \citep{wang2026epro} (also \citealp{ye2026alp}) uses a three-policy predictor $\hat{\mu}_\theta \propto \mu_0 \pi_\theta / \pi_0$ with Top-32 normalization and soft clipping.
By contrast, \texttt{SN-Bridge} jointly self-normalizes bridge weights and center over $(M{+}1)$ exchangeable draws, yielding a clip-free two-policy update with an exact selection objective and loss-path $\log Z(z)$ cancellation.
Unlike classical baselines \citep{williams1992reinforce,greensmith2004vr,ranganath2014bbvi}, SNIS \citep{agapiou2017importance}, sampled softmax \citep{jean2015sampledsoftmax}, or MTM \citep{liu2000multipletry}, coupling weight and center removes finite-$M$ drift identically.

%% file: sections/06_conclusion.tex
\section{Conclusion and Limitations}
\label{sec:conclusion}

We analyzed weighted-and-centered off-policy logit updates, showing that exact baseline-shift invariance locks weights and baselines via one measure $\Phi(p_\theta, q)$.
Instantiating $\Phi_\gamma = p_\theta^\gamma q^{1-\gamma}$ over $M$ i.i.d.\ shadow tokens yields \texttt{SN-Bridge}($\gamma$), the exact logit gradient of a sampled-selection objective with finite-$M$ shift invariance, bounded logit updates, and loss-path $\log Z(z)$ cancellation.
On 4B and 30B-A3B MoE (no R3), \texttt{SN-Bridge} strongly beats clipped IS; on 30B-A3B, it surpasses Top-32 SC by $+8.65$~pp across all seven benchmarks at $4\times$ less metadata.

\paragraph{Limitations and Future Work.}
(1)~Fusing the LM-head projection $z_{X_k} = h_t^\top W_{X_k}$ for full $O(NdV) \to O(NdM)$ forward savings remains systems follow-up.
(2)~\texttt{SN-Bridge} corrects token conditionals rather than prefix visitation mismatch.
(3)~Main runs use a single training seed; multi-seed verification, comparing Regularized SC, and toggling R3 at 30B remain important next steps.\label{end:mainbody}

%% file: sections/appendix.tex
\section{Additional Proofs and Theoretical Derivations}
\label{app:proofs}

\subsection{Proof of \cref{thm:master} and \cref{cor:conservation}}

\begin{proof}[Proof of \cref{thm:master}]
Shift invariance follows from $\mathbf{1}^\top(\delta_y - m) = 1 - \mathbf{1}^\top m = 0$.
For sufficiency of \cref{eq:master}, taking the expectation under $y \sim q$ over $\operatorname{supp}(q) \supseteq \operatorname{supp}(\Phi)$ gives
\begin{equation}
\mathbb{E}_{y \sim q}\big[g_\Phi(y)\big]
= \sum_{y \in \operatorname{supp}(q)} \Phi(y)\!\left(\delta_y - \frac{\Phi}{Z_\Phi}\right)
= \Phi - Z_\Phi\frac{\Phi}{Z_\Phi} = \mathbf{0}.
\end{equation}
Conversely, if $\mathbb{E}_{y \sim q}[w(y)(\delta_y - m)] = \mathbf{0}$, defining $\Phi(y) \triangleq q(y) w(y) \ge 0$ gives $\operatorname{supp}(\Phi) \subseteq \operatorname{supp}(q)$, $Z_\Phi = \mathbb{E}_q[w] > 0$, and $\Phi = Z_\Phi m$, which uniquely locks $m = \Phi / Z_\Phi$.
At $p_\theta = q = p$, $w_\Phi(y)$ is constant in $y$ iff $\Phi(p, p) \propto p$, yielding $m_\Phi = p$.
\end{proof}

\begin{proof}[Proof of \cref{cor:conservation}]
Under $Z_\Phi = \mathbb{E}_{y\sim q}[w_\Phi(y)] = 1$, \cref{thm:master} gives $\Phi = m_\Phi \in \Delta(\mathcal{V})$ and $w_\Phi(y) = m_\Phi(y)/q(y)$ on $\operatorname{supp}(q)$.
Part~(a): setting $m_\Phi = p_\theta$ yields $w_\Phi(y) = p_\theta(y)/q(y)$, which diverges as $\inf_{v \in \operatorname{supp}(p_\theta)} q(v)/p_\theta(v) \to 0$.
Part~(b): if $w_\Phi(v) \le C$ for all $v \in \operatorname{supp}(q)$, then $m_\Phi(v) = q(v)w_\Phi(v) \le C q(v)$ for every $v \in \mathcal{V}$, so $m_\Phi$ cannot be independent of $q$.
Note that the unit-scale condition $Z_\Phi = 1$ is essential: without it, the globally downscaled measure $\Phi(v) = a(p_\theta, q)\,p_\theta(v)$ with $a(p_\theta, q) = \min_u \frac{q(u)}{p_\theta(u)}$ yields $m_\Phi = p_\theta$ (independent of $q$) and $w_\Phi(v) \le 1$, at the cost of collapsing the expected update scale $\mathbb{E}_q[w_\Phi] = a(p_\theta, q) \to 0$ whenever any single token has $q(u) \ll p_\theta(u)$.
\end{proof}

\subsection{Proof of \cref{prop:exact-obj} and \cref{thm:zero-drift}}

\begin{proof}[Proof of \cref{prop:exact-obj}]
Write $s_k(z) \triangleq \gamma(z_{X_k} - \log q(X_k))$ so that $\alpha_k^{(\gamma)} = \exp(s_k) / \sum_{j=0}^M \exp(s_j)$.
By the chain rule, $\frac{\partial \alpha_0^{(\gamma)}}{\partial s_j} = \alpha_0^{(\gamma)}(\mathbb{I}[j = 0] - \alpha_j^{(\gamma)})$ and $\nabla_z s_j = \gamma\,\delta_{X_j}$, hence
\begin{equation}
\nabla_z \alpha_0^{(\gamma)}
= \gamma\,\alpha_0^{(\gamma)}\!\left(\delta_{X_0} - \sum_{k=0}^{M}\alpha_k^{(\gamma)}\delta_{X_k}\right).
\end{equation}
Multiplying by $-\frac{c_M}{\gamma} A(X_0)$ (for fixed $A(X_0)$) yields $\nabla_z\big[-\frac{c_M}{\gamma}A(X_0)\alpha_0^{(\gamma)}\big] = g_{\mathrm{SNB}}(S)$ identically.
For $\gamma \to 0^+$, expanding $\alpha_0^{(\gamma)} = \frac{1}{M+1} + \frac{\gamma}{M+1}\big(u_0 - \frac{1}{M+1}\sum_{k=0}^M u_k\big) + O(\gamma^2)$ where $u_k \triangleq z_{X_k} - \log q(X_k)$ and multiplying by $-\frac{c_M}{\gamma}A(X_0) = -\frac{(M+1)^2}{M\gamma}A(X_0)$ gives the limit $-A(X_0)\big(u_0 - \frac{1}{M}\sum_{k=1}^M u_k\big)$, whose logit gradient is $-A(X_0)\big(\delta_{X_0} - \frac{1}{M}\sum_{k=1}^M \delta_{X_k}\big)$.
\end{proof}

\begin{proof}[Proof of \cref{thm:zero-drift}]
For part~(a), by exchangeability of $S = (X_0, \dots, X_M)$ and permutation equivariance of $\alpha_j^{(\gamma)}$, every $v_j \triangleq \alpha_j^{(\gamma)}(\delta_{X_j} - \sum_{k=0}^M \alpha_k^{(\gamma)}\delta_{X_k})$ is identically distributed.
Averaging over $j = 0, \dots, M$ and using $\sum_{j=0}^M \alpha_j^{(\gamma)} = 1$ gives
\begin{equation}
\mathbb{E}[v_0] = \frac{1}{M+1}\mathbb{E}\!\left[\sum_{j=0}^{M}\alpha_j^{(\gamma)}\delta_{X_j} - \sum_{k=0}^{M}\alpha_k^{(\gamma)}\delta_{X_k}\right] = \mathbf{0},
\end{equation}
so $\mathbb{E}_S[G(S)] = c_M\mathbb{E}[v_0] = \mathbf{0}$ and hence $\mathbb{E}_S[(A(X_0) + b(h))G(S) \mid h] = \mathbb{E}_S[A(X_0)G(S) \mid h]$.
Support invariance follows from $X_k \in \operatorname{supp}(q)$ a.s.
For part~(b), starting from \cref{eq:grad}, $g_{\mathrm{SNB}}(S) = -c_M \sum_{k=1}^M A(X_0)\alpha_0^{(\gamma)}\alpha_k^{(\gamma)}(\delta_{X_0} - \delta_{X_k})$.
For each $k \in \{1, \dots, M\}$, swapping indices $0 \leftrightarrow k$ leaves the joint distribution of $S$ and the symmetric product $\alpha_0^{(\gamma)}\alpha_k^{(\gamma)}$ invariant while negating $\delta_{X_0} - \delta_{X_k}$, so
\begin{equation}
\mathbb{E}_S\!\left[A(X_0)\alpha_0^{(\gamma)}\alpha_k^{(\gamma)}(\delta_{X_0} - \delta_{X_k})\right]
= -\mathbb{E}_S\!\left[A(X_k)\alpha_0^{(\gamma)}\alpha_k^{(\gamma)}(\delta_{X_0} - \delta_{X_k})\right].
\end{equation}
Averaging the two equal expectations yields \cref{eq:pairwise-signal}.
\end{proof}

\subsection{Proof of \cref{prop:bounded} and \cref{prop:double-cancel}}

\begin{proof}[Proof of \cref{prop:double-cancel}]
Part~(a) holds by shift invariance of $\operatorname{softmax}$ (subtracting $\gamma\log Z(z)$ from every argument leaves $\alpha_k^{(\gamma)}$ unchanged) and $\sum_{k=0}^M \alpha_k^{(\gamma)} = 1$ (canceling $\log Z(z)$ in $z_{X_0} - \sum_k \alpha_k^{(\gamma)} z_{X_k}$).
For~(b), exchangeability of $S = (X_0, \dots, X_M)$ implies identical marginals for $\alpha_k^{(\gamma)}$, so $(M+1)\mathbb{E}[\alpha_0^{(\gamma)}] = \mathbb{E}[\sum_{k=0}^M \alpha_k^{(\gamma)}] = 1$.
\end{proof}

\begin{proof}[Proof of \cref{prop:bounded}]
Using $\delta_{X_0} - \sum_{k=0}^M \alpha_k^{(\gamma)}\delta_{X_k} = (1 - \alpha_0^{(\gamma)})\delta_{X_0} - \sum_{k=1}^M \alpha_k^{(\gamma)}\delta_{X_k}$ and $\sum_{k=1}^M \alpha_k^{(\gamma)} = 1 - \alpha_0^{(\gamma)} \ge 0$, the triangle inequality gives
\begin{equation}
\left\|\delta_{X_0} - \sum_{k=0}^{M} \alpha_k^{(\gamma)}\delta_{X_k}\right\|_1 \le (1 - \alpha_0^{(\gamma)}) + \sum_{k=1}^{M} \alpha_k^{(\gamma)} = 2(1 - \alpha_0^{(\gamma)}).
\end{equation}
Multiplying by $|A|\,c_M\,\alpha_0^{(\gamma)}$ yields $\|g_{\mathrm{SNB}}(S)\|_1 \le 2|A|\,c_M\,\alpha_0^{(\gamma)}(1 - \alpha_0^{(\gamma)})$.
Since $\alpha_0^{(\gamma)} \in (0, 1)$, maximizing $u(1-u) \le \frac{1}{4}$ at $u = \frac{1}{2}$ yields the uniform upper bound $\frac{c_M}{2}|A| = \frac{(M+1)^2}{2M}|A|$.
For the effective response $w_{\mathrm{eff}}(r_0)$, write $r_k \triangleq p_\theta(X_k)/q(X_k)$ so that $\alpha_0^{(\gamma)} = \frac{r_0^\gamma}{r_0^\gamma + \sum_{k=1}^M r_k^\gamma}$.
Substituting the typical value $r_k \approx 1$ for $k = 1, \dots, M$ yields $\alpha_0^{(\gamma)} \approx \frac{r_0^\gamma}{r_0^\gamma + M}$ and $1 - \alpha_0^{(\gamma)} \approx \frac{M}{r_0^\gamma + M}$, hence
\begin{equation}
w_{\mathrm{eff}}(r_0) = \frac{(M+1)^2}{M}\,\alpha_0^{(\gamma)}(1 - \alpha_0^{(\gamma)}) \approx \frac{(M+1)^2\,r_0^\gamma}{(r_0^\gamma + M)^2}.
\end{equation}
Differentiating with respect to $r_0$ gives $w'_{\mathrm{eff}}(r_0) = (M+1)^2 \gamma r_0^{\gamma-1}\frac{M - r_0^\gamma}{(r_0^\gamma + M)^3}$, which (for $\gamma > 0$) vanishes uniquely at $r_0 = M^{1/\gamma}$ with maximum value $\frac{(M+1)^2}{4M}$ and evaluates to $w_{\mathrm{eff}}(1) = 1$, $w'_{\mathrm{eff}}(1) = \gamma\frac{M-1}{M+1}$.
\end{proof}

\subsection{Proof of \cref{thm:asymptotic}}

\begin{proof}
Fix $X_0 \in \operatorname{supp}(q)$ and let $r(v) \triangleq p_\theta(v)/q(v)$.
For i.i.d.\ shadow samples $X_1, \dots, X_M \sim q$ independent of $X_0$, define the empirical averages
\begin{equation}
\widehat{Z}_M \triangleq \frac{1}{M+1}\sum_{j=0}^{M} r(X_j)^\gamma,
\qquad
\widehat{N}_M \triangleq \frac{1}{M+1}\sum_{k=0}^{M} r(X_k)^\gamma \delta_{X_k}.
\end{equation}
By the Strong Law of Large Numbers and the assumption $Z_{\Phi_\gamma} = \mathbb{E}_q[r(X)^\gamma] < \infty$, as $M \to \infty$ we have $\widehat{Z}_M \xrightarrow{\mathrm{a.s.}} Z_{\Phi_\gamma} > 0$ and $\widehat{N}_M \xrightarrow{\mathrm{a.s.}} \sum_{v \in \mathcal{V}} q(v) r(v)^\gamma \delta_v = \Phi_\gamma$ coordinatewise in $\mathbb{R}^V$.
Therefore,
\begin{equation}
(M+1)\,\alpha_0^{(\gamma)} = \frac{r(X_0)^\gamma}{\widehat{Z}_M} \xrightarrow{\mathrm{a.s.}} \frac{r(X_0)^\gamma}{Z_{\Phi_\gamma}},
\qquad
\sum_{k=0}^{M}\alpha_k^{(\gamma)}\delta_{X_k} = \frac{\widehat{N}_M}{\widehat{Z}_M} \xrightarrow{\mathrm{a.s.}} \frac{\Phi_\gamma}{Z_{\Phi_\gamma}} = m_{\Phi_\gamma}.
\end{equation}
Since $\frac{M+1}{M} \to 1$, multiplying $(M+1)\alpha_0^{(\gamma)} \cdot \frac{M+1}{M} = c_M \alpha_0^{(\gamma)}$ by $-A(X_0)(\delta_{X_0} - \sum_{k=0}^M \alpha_k^{(\gamma)}\delta_{X_k})$ yields $g_{\mathrm{SNB}}(S) \xrightarrow{\mathrm{a.s.}} -\frac{A(X_0)}{Z_{\Phi_\gamma}} r(X_0)^\gamma (\delta_{X_0} - m_{\Phi_\gamma}) = -\frac{A(X_0)}{Z_{\Phi_\gamma}} g_{\Phi_\gamma}(X_0)$.
\end{proof}

\subsection{Variance Analysis of Coupled Circular Stratification (\texttt{cond\_strat})}

Consider the normalized $\gamma = 0$ update direction $G_v \triangleq \mathbb{I}[X_0 = v] - \bar{\delta}_{X_{1:M}}(v)$, where $\bar{\delta}_{X_{1:M}}(v) \triangleq \frac{1}{M}\sum_{k=1}^M \mathbb{I}[X_k = v]$ averages over the $M$ shadow draws only (so $\mathbb{E}[G_v] = 0$).
Under plain i.i.d.\ sampling ($X_0, \dots, X_M \stackrel{\text{i.i.d.}}{\sim} q$), $\mathbb{I}[X_0 = v]$ and $\bar{\delta}_{X_{1:M}}(v)$ are independent, yielding
\begin{equation}
\operatorname{Var}_{\mathrm{iid}}(G_v)
= \operatorname{Var}(\mathbb{I}[X_0 = v]) + \operatorname{Var}(\bar{\delta}_{X_{1:M}}(v))
= \left(1 + \frac{1}{M}\right) q(v)\big(1 - q(v)\big).
\end{equation}
Now consider the cyclically invariant circular stratified coupling $U_k = (U_0 + \frac{k}{M+1}) \bmod 1$ with $U_0 \sim \mathrm{Unif}[0,1)$ and $X_k = F_q^{-1}(U_k)$ for $k = 0, \dots, M$.
For any rare token $v \in \mathcal{V}$ with $q(v) \le \frac{1}{M+1}$, the CDF interval of $v$ has width $q(v) \le \frac{1}{M+1}$, so at most one point of the equispaced grid $\{U_0, \dots, U_M\}$ can fall into the interval of $v$.
Consequently, the events $\{X_0 = v\}, \dots, \{X_M = v\}$ are mutually exclusive (each with probability $q(v)$), giving $\operatorname{Cov}(\mathbb{I}[X_0 = v], \mathbb{I}[X_k = v]) = -q(v)^2 < 0$ for $k \ge 1$ and $G_v \in \{+1, -\frac{1}{M}, 0\}$ with probabilities $q(v)$, $M q(v)$, and $1 - (M+1)q(v)$, respectively.
Therefore,
\begin{equation}
\operatorname{Var}_{\mathrm{circular}}(G_v)
= \mathbb{E}[G_v^2]
= 1^2 \cdot q(v) + \left(\frac{1}{M}\right)^2 \cdot M q(v)
= \left(1 + \frac{1}{M}\right) q(v)
> \operatorname{Var}_{\mathrm{iid}}(G_v).
\end{equation}
Thus circular coupling strictly increases coordinatewise variance on every token with $q(v) \le \frac{1}{M+1}$ for $\gamma = 0$.
(Note that if one instead wrote the $(M+1)$-token average $\hat{p}_S = \frac{1}{M+1}\sum_{j=0}^M \delta_{X_j}$ including $X_0$, the self-term gives $\operatorname{Cov}(\mathbb{I}[X_0=v], \hat{p}_S(v)) = \frac{q(v)}{M+1} - q(v)^2 \ge 0$, while the scaled difference $\frac{M+1}{M}(\delta_{X_0} - \hat{p}_S) \equiv G$ has the exact same inflated variance above.)
For general $\gamma > 0$ with random $\alpha_k^{(\gamma)}$ and stochastic advantages, \cref{tab:ablations}(b) empirically confirms that \texttt{cond\_strat} increases gradient norm and KL while lowering accuracy relative to plain i.i.d.\ shadow sampling.

\section{Relation to Explicit KL Regularization}
\label{app:kl-reg}

Practical off-policy RL methods often add an explicit unweighted KL penalty $+\beta D_{\mathrm{KL}}$ ($\beta > 0$) to REINFORCE or Score Centering (e.g., \texttt{StableReinforce}-style objectives and Regularized Score Centering; \citealp{bai2026regularizedsc}).
Here we show step by step (i)~why explicit $+\beta D_{\mathrm{KL}}$ lies outside the zero-drift family of \cref{thm:master}, and (ii)~what exact stationary target policy $p_\theta^*$ each regularized loss optimizes.

\paragraph{Logit-Space KL Gradients.}
Since $\nabla_z \log p_\theta(y) = \delta_y - p_\theta$ and $\nabla_z p_\theta(v) = p_\theta(v)(\delta_v - p_\theta)$, the logit gradients of the Forward KL $D_{\mathrm{KL}}(q \| p_\theta) = \sum_v q(v)\log\frac{q(v)}{p_\theta(v)}$ and Reverse KL $D_{\mathrm{KL}}(p_\theta \| \pi_{\mathrm{ref}}) = \sum_v p_\theta(v)\log\frac{p_\theta(v)}{\pi_{\mathrm{ref}}(v)}$ are
\begin{align}
\nabla_z D_{\mathrm{KL}}(q \,\|\, p_\theta)
&= -\sum_{v \in \mathcal{V}} q(v)(\delta_v - p_\theta) = p_\theta - q, \label{eq:app-fkl-grad} \\
\nabla_z D_{\mathrm{KL}}(p_\theta \,\|\, \pi_{\mathrm{ref}})
&= \sum_{v \in \mathcal{V}} p_\theta(v)\!\left(\log\frac{p_\theta(v)}{\pi_{\mathrm{ref}}(v)} + 1\right)(\delta_v - p_\theta)
= \operatorname{Cov}_{p_\theta}\!\left(\log\frac{p_\theta}{\pi_{\mathrm{ref}}},\;\delta_y\right). \label{eq:app-rkl-grad}
\end{align}
From \cref{eq:app-fkl-grad}, Score Centering is equivalent to an \emph{advantage-weighted} Forward-KL surrogate $\mathcal{L}_{\mathrm{SC}}(y) = -A(y)[\log p_\theta(y) + D_{\mathrm{KL}}(q \| p_\theta)]$, whose gradient is
\begin{equation}
\nabla_z \mathcal{L}_{\mathrm{SC}}(y) = -A(y)\big[(\delta_y - p_\theta) + (p_\theta - q)\big] = -A(y)(\delta_y - q).
\end{equation}
Because this Forward-KL term is multiplied by $-A(y)$, it is linear in $A(y)$ and eliminates baseline-shift drift ($\mathbb{E}_{y\sim q}[-b(h)(\delta_y - q)] = \mathbf{0}$ for any constant shift $b(h)$), placing it inside \cref{thm:master} with $\Phi = q$.
By contrast, adding an \emph{unweighted} penalty $+\beta D_{\mathrm{KL}}$ injects an $A$-independent restoring gradient that does not vanish at $A \equiv 0$; although adding an $A$-independent term to an already shift-invariant estimator preserves invariance to constant advantage shifts, the combined update lies outside the homogeneous form of \cref{thm:master} and instead defines a regularized stationary target $p_\theta^*$ where $\mathbb{E}_{y\sim q}[g(y)] = \mathbf{0}$.

Let $\bar{A} \triangleq \mathbb{E}_{y\sim q}[A(y)]$. Solving $\mathbb{E}_{y\sim q}[g(y)] = \mathbf{0}$ coordinatewise yields three candidate stationary policies (when feasible on the interior of $\Delta(\mathcal{V})$):

\paragraph{1. Plain Off-Policy REINFORCE $+ \beta D_{\mathrm{KL}}(q \| p_\theta)$.}
Using \cref{eq:app-fkl-grad} and adding/subtracting $\bar{A} q$,
\begin{align}
\mathbb{E}_{y \sim q}\!\big[-A(y)(\delta_y - p_\theta) + \beta(p_\theta - q)\big]
&= -\sum_v q(v)A(v)\delta_v + \bar{A}\,p_\theta + \beta(p_\theta - q) \nonumber \\
&= -\sum_v q(v)\big(A(v) - \bar{A}\big)\delta_v + (\bar{A} + \beta)(p_\theta - q) = \mathbf{0}.
\end{align}
When $\beta + \bar{A} \neq 0$, setting coordinate $v$ to zero gives $-q(v)(A(v)-\bar{A}) + (\bar{A}+\beta)(p_\theta^*(v) - q(v)) = 0$, so
\begin{equation}
p_\theta^*(v) = q(v)\!\left(1 + \frac{A(v) - \bar{A}}{\beta + \bar{A}}\right),
\end{equation}
which defines a valid interior stationary policy only when $p_\theta^*(v) > 0$ for all $v \in \operatorname{supp}(q)$.
Because plain REINFORCE is not drift-free, its effective regularization weight $\beta_{\mathrm{eff}} = \beta + \bar{A}$ is corrupted by the advantage mean $\bar{A}$: under persistent negative-advantage skew ($\bar{A} < -\beta$), $\beta_{\mathrm{eff}}$ flips sign into repulsive anti-KL divergence and can destabilize training.

\paragraph{2. Score Centering $+ \beta D_{\mathrm{KL}}(q \| p_\theta)$.}
Replacing $(\delta_y - p_\theta)$ by $(\delta_y - q)$ cancels the $\bar{A}(p_\theta - q)$ drift identically:
\begin{align}
\mathbb{E}_{y \sim q}\!\big[-A(y)(\delta_y - q) + \beta(p_\theta - q)\big]
&= -\sum_v q(v)A(v)\delta_v + \bar{A}\,q + \beta(p_\theta - q) \nonumber \\
&= -\sum_v q(v)\big(A(v) - \bar{A}\big)\delta_v + \beta(p_\theta - q) = \mathbf{0}.
\end{align}
Setting coordinate $v$ to zero yields
\begin{equation}
p_\theta^*(v) = q(v)\!\left(1 + \frac{A(v) - \bar{A}}{\beta}\right),
\end{equation}
which lies on the probability simplex whenever $\beta \ge \max_v (\bar{A} - A(v))$.
This restores exact invariance to constant advantage shifts ($A \mapsto A + c$) and is the exact unbiased gradient of the first-order linearized trust-region objective $\max_\theta \mathbb{E}_q[(A(y)-\bar{A})\log p_\theta(y)] - \beta D_{\mathrm{KL}}(q \| p_\theta)$ anchored around $q$.

\paragraph{3. Bridge Estimators with Reverse-KL-Shaped Advantage.}
Adding an external Reverse-KL gradient \cref{eq:app-rkl-grad} to exact IS ($\gamma = 1$) gives $-\operatorname{Cov}_{p_\theta}(A - \beta\log\frac{p_\theta}{\pi_{\mathrm{ref}}}, \delta_y) = \mathbf{0}$, whose stationary point is the Gibbs target $p_\theta^*(v) \propto \pi_{\mathrm{ref}}(v)\exp(A(v)/\beta)$; adding it outside a bridge with $\gamma < 1$ (e.g., \citealp{bai2026regularizedsc}) mixes $m_{\Phi_\gamma}$- and $p_\theta$-weighted gradients.
If Reverse KL is instead folded into the advantage as $\tilde{A}(y) \triangleq A(y) - \beta\log\frac{p_\theta(y)}{\pi_{\mathrm{ref}}(y)}$, then for \emph{any} bridge $\Phi_\gamma = p_\theta^\gamma q^{1-\gamma}$ ($\gamma \in [0, 1]$) with normalized measure $m_{\Phi_\gamma} = \Phi_\gamma / Z_{\Phi_\gamma}$,
\begin{equation}
\mathbb{E}_{y \sim q}\!\big[-\tilde{A}(y)\,g_{\Phi_\gamma}(y)\big]
= -\sum_{v \in \mathcal{V}} \Phi_\gamma(v)\,\tilde{A}(v)(\delta_v - m_{\Phi_\gamma})
= -Z_{\Phi_\gamma}\operatorname{Cov}_{m_{\Phi_\gamma}}\!\big(\tilde{A}(y),\,\delta_y\big) = \mathbf{0}.
\end{equation}
The covariance vanishes if and only if $\tilde{A}(v) = A(v) - \beta\log\frac{p_\theta^*(v)}{\pi_{\mathrm{ref}}(v)}$ is constant on $\operatorname{supp}(m_{\Phi_\gamma})$, giving
\begin{equation}
p_\theta^*(v) \propto \pi_{\mathrm{ref}}(v)\exp\!\left(\frac{A(v)}{\beta}\right)
\end{equation}
for every $\gamma \in [0, 1]$.
Moreover, at this Gibbs policy $\tilde{A}(v)$ is constant across $v$, so by \cref{thm:zero-drift} ($\mathbb{E}_S[G(S)] = \mathbf{0}$), the expected finite-$M$ \texttt{SN-Bridge} update also vanishes identically: $p_\theta^*$ remains a stationary point for every $\gamma \in [0, 1]$ and every finite $M \ge 1$.
\cref{tab:kl-targets} summarizes all three cases.

\begin{table}[htbp]
\caption{Summary of stationary policies $p_\theta^*$ induced by explicit KL regularization ($\bar{A} \triangleq \mathbb{E}_q[A(y)]$).}
\label{tab:kl-targets}
\vskip 0.05in
\begin{center}
\resizebox{\textwidth}{!}{%
\begin{tabular}{@{}llll@{}}
\toprule
Objective & Expected logit gradient $\mathbb{E}_{y\sim q}[g(y)]$ & Stationary target $p_\theta^*(v)$ & Key property \\
\midrule
REINFORCE $+ \beta D_{\mathrm{KL}}(q \| p_\theta)$ & $-\operatorname{Cov}_q(A,\delta_y) + (\bar{A}+\beta)(p_\theta - q)$ & $q(v)\!\left(1 + \frac{A(v)-\bar{A}}{\beta + \bar{A}}\right)$ & Drift-corrupted: $\beta_{\mathrm{eff}}=\beta+\bar{A}$ flips sign if $\bar{A}<-\beta$ \\
Score Centering $+ \beta D_{\mathrm{KL}}(q \| p_\theta)$ & $-\operatorname{Cov}_q(A,\delta_y) + \beta(p_\theta - q)$ & $q(v)\!\left(1 + \frac{A(v)-\bar{A}}{\beta}\right)$ & Shift-invariant; linear trust region anchored at $q$ \\
Bridge $\Phi_\gamma$ with $\tilde{A} = A - \beta\log\frac{p_\theta}{\pi_{\mathrm{ref}}}$ & $-Z_{\Phi_\gamma}\operatorname{Cov}_{m_{\Phi_\gamma}}(\tilde{A}, \delta_y)$ & $\propto \pi_{\mathrm{ref}}(v)\exp\!\big(\frac{A(v)}{\beta}\big)$ & Exact Gibbs target; invariant for all $\gamma \in [0, 1]$ \\
\bottomrule
\end{tabular}%
}
\end{center}
\end{table}

\section{Training Hyperparameters and Hardware Configuration}
\label{app:hyperparams}

\cref{tab:hyperparams} lists the exact training, rollout, and cluster parameters for our unified Dense 4B and MoE 30B asynchronous benchmarks.

\begin{table}[htbp]
\caption{Complete configuration for our unified Dense 4B and MoE 30B asynchronous benchmarks.}
\label{tab:hyperparams}
\vskip 0.08in
\begin{center}
\resizebox{0.9\textwidth}{!}{%
\begin{tabular}{@{}lll@{}}
\toprule
Parameter & Dense 4B & MoE 30B \\
\midrule
Base model & \texttt{Qwen3-4B-Base} & \texttt{Qwen3-30B-A3B-Base} \\
Architecture & Dense 4B & MoE 30.5B / 3.3B active (128E top-8) \\
Train / Val datasets & \texttt{DAPO-12288} / \texttt{Val-128} (seed-42 holdout) & \texttt{DAPO-12288} / \texttt{Val-128} (seed-42 holdout) \\
Max prompt / response len & $2048$ / $8192$ & $2048$ / $8192$ \\
Rollout sampling ($q$) & \texttt{temp=1.0}, \texttt{top\_p=1.0}, \texttt{top\_k=-1} & \texttt{temp=1.0}, \texttt{top\_p=1.0}, \texttt{top\_k=-1} \\
GRPO advantage & Prompt-local, std-norm ($\epsilon{=}10^{-6}$) & Prompt-local, std-norm ($\epsilon{=}10^{-6}$) \\
GRPO + ICEPOP params & PPO clip $\epsilon{=}0.2$, ICEPOP $[0.5, 5.0]$ & PPO clip $\epsilon{=}0.2$, ICEPOP $[0.5, 5.0]$ \\
Top-32 SC tail handling & Exact top-32 + collapsed residual $q_{\mathrm{tail}}$ & Exact top-32 + collapsed residual $q_{\mathrm{tail}}$ \\
Optimizer / LR & AdamW, $1\times 10^{-6}$ const & AdamW, $2\times 10^{-6}$ const \\
Weight decay / Grad clip & $0.1$ / $1.0$ & $0.1$ / $1.0$ \\
Mini-batch / $n$ rollouts & $16$ / $8$ ($128$ seqs) & $16$ / $8$ ($128$ seqs) \\
Sync cadence / Warmup & \texttt{sync=32}, \texttt{warmup=1} & \texttt{sync=32}, \texttt{warmup=1} \\
Steady-state lag & $32\text{--}63$ Adam updates & $32\text{--}63$ Adam updates \\
Total optimizer updates & $768$ ($24$ syncs) & $768$ ($24$ syncs) \\
Learner engine & Megatron BF16 & Megatron BF16 ($\text{TP}{=}4,\text{PP}{=}2,\text{EP}{=}8$) \\
Rollout engine & SGLang FP8 + NVFP4 KV & SGLang FP8 + NVFP4 KV ($\text{TP}{=}4,\text{EP}{=}4$) \\
Rollout Router Replay (R3) & N/A (dense) & \textbf{Disabled} \\
Cluster hardware & 2 nodes ($16\times$RTX~5090) & 4 nodes ($32\times$RTX~5090) \\
\bottomrule
\end{tabular}%
}
\end{center}
\end{table}

\paragraph{Memory Configuration and Checkpoint Verification.}
\label{app:systems}
To fit 30B-A3B 8K-context training within 32~GiB GPU memory on RTX~5090 nodes, we enable Megatron-LM's native \texttt{HybridDeviceOptimizer} CPU offload (keeping FP32 master weights and Adam states in host RAM, reducing peak trainer VRAM to $15.58\,\text{GB}$).
For the 30B Score Centering run, all $768$ optimizer updates and distributed checkpoint shards completed prior to a finalization OOM before step-768 validation; the step-768 BF16 weights were reconstructed from the saved distributed checkpoint (verified bit-exact, $\max|\Delta W|{=}0.0$, on the finished 30B \texttt{SN-Bridge} checkpoint) and evaluated on \texttt{Val-128} under SGLang BF16 ($60/128 = 46.88\%$).

\section{Additional Experimental Results}
\label{app:ablations}

\cref{tab:app-train-summary} summarizes training-time \texttt{Val-128} accuracy, late-stage training reward, and off-policy $\mathrm{ppo\_kl}$ corresponding to \cref{fig:4b-high-staleness,fig:30b-moe}.
\cref{tab:app-passk} reports downstream \texttt{pass@k} scores corresponding to \cref{tab:main-results}. Across all downstream tables, \textbf{Avg.} is the equal-weighted macro average over the seven benchmarks on identical full problem sets.
\cref{app:unified-4b-abl} presents controlled ablations over shadow count $M \in \{1, 4, 8, 16\}$ and bridge temperature $\gamma \in \{0.0, 0.5, 1.0\}$ (including same-implementation $\gamma{=}0$ Monte Carlo Score Centering) on both Dense 4B and MoE 30B.

\begin{table}[htbp]
\caption{Training-time summary statistics on \texttt{DAPO-12288/Val-128} (8K CoT, \texttt{sync=32}, lag 32--63 updates, 768 updates). Train Reward is the final 32-step mean (\texttt{s737--768}). $^*$\texttt{GRPO+ICEPOP} logs KL against recomputed BF16 $\pi_{\mathrm{old}}$ rather than $q$. $^\dagger$Bit-exactly recovered step-768 BF16 checkpoint (\cref{app:systems}).}
\label{tab:app-train-summary}
\vskip 0.05in
\begin{center}
\resizebox{0.92\textwidth}{!}{%
\begin{tabular}{@{}lcccccc@{}}
\toprule
Method & \texttt{Avg} (\texttt{s32--768}) & \texttt{Last-5} (\texttt{s640--768}) & \texttt{Peak} & \texttt{Final} (\texttt{s768}) & Train Reward & $\mathrm{ppo\_kl}$ (mean / max) \\
\midrule
\multicolumn{7}{@{}l}{\textit{Dense 4B: \texttt{Qwen3-4B-Base} ($\text{lr}{=}1\times 10^{-6}$, 16$\times$RTX~5090)}} \\
GRPO + ICEPOP (3-policy) & $27.93$ & $30.78$ & $35.94$ & $31.25$ & $0.338$ & $0.0005 / 0.0018^*$ \\
Score Centering (Top-32) & $\mathbf{37.96}$ & $41.41$ & $46.09$ & $45.31$ & $0.428$ & $0.0247 / 0.0483$ \\
\texttt{SN-Bridge} ($M{=}8, \gamma{=}0.5$, ours) & $37.73$ & $\mathbf{44.53}$ & $\mathbf{50.00}$ & $\mathbf{47.66}$ & $\mathbf{0.466}$ & $0.0239 / 0.0566$ \\
\midrule
\multicolumn{7}{@{}l}{\textit{MoE 30B: \texttt{Qwen3-30B-A3B-Base} (\textbf{no R3 replay}, $\text{lr}{=}2\times 10^{-6}$, 32$\times$RTX~5090)}} \\
GRPO + ICEPOP (3-policy) & $35.12$ & $28.75$ & $50.00$ & $23.44$ & $0.262$ & $0.016 / 0.452^*$ \\
Score Centering (Top-32) & $43.49$ & $45.00$ & $53.12$ & $46.88^\dagger$ & $0.476$ & $0.158 / 0.617$ \\
\texttt{SN-Bridge} ($M{=}8, \gamma{=}0.5$, ours) & $\mathbf{50.00}$ & $\mathbf{55.47}$ & $\mathbf{60.16}$ & $\mathbf{53.91}$ & $\mathbf{0.585}$ & $\mathbf{0.032 / 0.078}$ \\
\bottomrule
\end{tabular}%
}
\end{center}
\end{table}

\begin{table}[htbp]
\caption{Downstream \texttt{pass@k} (\%) corresponding to \cref{tab:main-results} (\texttt{max\_tokens=8192}; \texttt{MATH-500} \texttt{pass@4}; \texttt{AMC 22--24} \texttt{pass@8}; \texttt{AIME 24/25/26} and \texttt{HMMT 25/26} \texttt{pass@16}).}
\label{tab:app-passk}
\vskip 0.05in
\begin{center}
\resizebox{0.92\textwidth}{!}{%
\begin{tabular}{@{}lcccccccc@{}}
\toprule
Method & \texttt{MATH-500} & \texttt{AMC 22--24} & \texttt{AIME24} & \texttt{AIME25} & \texttt{AIME26} & \texttt{HMMT25} & \texttt{HMMT26} & \textbf{Avg.} \\
\midrule
\multicolumn{9}{@{}l}{\textit{Dense 4B: \texttt{Qwen3-4B-Base} (max response $8192$, $\text{lr}{=}1\times 10^{-6}$)}} \\
Base & $87.00$ & $64.93$ & $23.33$ & $36.67$ & $20.00$ & $10.00$ & $15.15$ & $36.73$ \\
GRPO + ICEPOP (3-policy) & $90.20$ & $73.88$ & $\mathbf{46.67}$ & $40.00$ & $36.67$ & $20.00$ & $27.27$ & $47.81$ \\
Score Centering (Top-32) & $\mathbf{93.20}$ & $\mathbf{81.34}$ & $43.33$ & $\mathbf{43.33}$ & $36.67$ & $\mathbf{33.33}$ & $\mathbf{33.33}$ & $\mathbf{52.08}$ \\
\texttt{SN-Bridge} ($M{=}8, \gamma{=}0.5$, ours) & $92.20$ & $79.10$ & $\mathbf{46.67}$ & $40.00$ & $\mathbf{43.33}$ & $26.67$ & $\mathbf{33.33}$ & $51.61$ \\
\midrule
\multicolumn{9}{@{}l}{\textit{MoE 30B: \texttt{Qwen3-30B-A3B-Base} (\textbf{no R3 replay}, max response $8192$, $\text{lr}{=}2\times 10^{-6}$)}} \\
Base & $88.00$ & $70.90$ & $46.67$ & $26.67$ & $30.00$ & $20.00$ & $18.18$ & $42.92$ \\
GRPO + ICEPOP (3-policy) & $89.20$ & $66.42$ & $43.33$ & $\mathbf{43.33}$ & $36.67$ & $16.67$ & $21.21$ & $45.26$ \\
Score Centering (Top-32) & $91.00$ & $76.12$ & $50.00$ & $30.00$ & $33.33$ & $13.33$ & $21.21$ & $45.00$ \\
\texttt{SN-Bridge} ($M{=}8, \gamma{=}0.5$, ours) & $\mathbf{95.20}$ & $\mathbf{88.81}$ & $\mathbf{60.00}$ & $\mathbf{43.33}$ & $\mathbf{56.67}$ & $\mathbf{30.00}$ & $\mathbf{36.36}$ & $\mathbf{58.62}$ \\
\bottomrule
\end{tabular}%
}
\end{center}
\end{table}

\subsection{Ablations on Shadow Count $M$ and Bridge Temperature $\gamma$}
\label{app:unified-4b-abl}

To isolate the effects of shadow count $M$ and bridge temperature $\gamma$ (including the $\gamma{=}0$ Monte Carlo Score Centering limit) under the exact main-experiment protocol, we sweep $M \in \{1, 4, 8, 16\}$ (at fixed $\gamma = 0.5$) and $\gamma \in \{0.0, 0.5, 1.0\}$ (at fixed $M = 8$) on Dense 4B-8K, and ablate $\gamma \in \{0.0, 0.5\}$ (at fixed $M = 8$) on MoE 30B-8K without R3 (\cref{tab:app-4b-ablations,tab:app-4b-abl-benchmarks}).

\begin{table}[htbp]
\caption{Ablations over shadow count $M$ and bridge temperature $\gamma$ under the unified 8K protocol (\texttt{DAPO-12288}, \texttt{sync=32}, lag 32--63, 768 updates). Ceiling reports the typical-shadow maximum weight $\max_{r_0} w_{\mathrm{eff}}(r_0) = \frac{(M+1)^2}{4M}$ and peak location $r_0^* = M^{1/\gamma}$ from \cref{prop:bounded}. $^\ddagger$Cancelled at step 696 after collapsing at step 591. $^\dagger$Bit-exactly recovered step-768 BF16 checkpoint.}
\label{tab:app-4b-ablations}
\vskip 0.05in
\begin{center}
\resizebox{\textwidth}{!}{%
\begin{tabular}{@{}lccccccc@{}}
\toprule
Variant & Bits/tok & Ceiling ($r_0^*$) & \texttt{Val-128} Peak / Final & Reward (last-32) & $\mathrm{ppo\_kl}$ (mean / max) & Downstream \texttt{avg@k} & Downstream \texttt{pass@k} \\
\midrule
\multicolumn{8}{@{}l}{\textit{(a) Dense 4B-8K: Shadow count $M \in \{1, 4, 8, 16\}$ at fixed $\gamma = 0.5$}} \\
\texttt{SN-Bridge} ($M{=}1, \gamma{=}0.5$) & $64$ & $1.00\times$ ($1$) & $49.22 / 39.84$ & $0.411$ & $0.0287 / 0.0674$ & $28.62$ & $45.45$ \\
\texttt{SN-Bridge} ($M{=}4, \gamma{=}0.5$) & $256$ & $1.56\times$ ($16$) & $45.31 / 40.62$ & $0.394$ & $0.0234 / 0.0478$ & $31.21$ & $47.00$ \\
\texttt{SN-Bridge} ($M{=}8, \gamma{=}0.5$) & $512$ & $2.53\times$ ($64$) & $\mathbf{50.00} / \mathbf{47.66}$ & $\mathbf{0.466}$ & $0.0239 / 0.0566$ & $\mathbf{32.69}$ & $\mathbf{51.61}$ \\
\texttt{SN-Bridge} ($M{=}16, \gamma{=}0.5$)$^\ddagger$ & $1024$ & $4.52\times$ ($256$) & $47.66 / 0.00$ & $0.000$ & $0.0461 / 0.4301$ & --- (collapsed) & --- \\
\midrule
\multicolumn{8}{@{}l}{\textit{(b) Dense 4B-8K: Bridge temperature $\gamma \in \{0.0, 0.5, 1.0\}$ at fixed $M = 8$ (with Top-32 SC reference)}} \\
Score Centering (Top-32, full vocab) & $2048$ & $1.00\times$ (---) & $46.09 / 45.31$ & $0.428$ & $0.0247 / 0.0483$ & $31.75$ & $\mathbf{52.08}$ \\
\texttt{SN-Bridge} ($M{=}8, \gamma{=}0.0$, MC SC) & $256$ & $1.00\times$ (---) & $49.22 / \mathbf{49.22}$ & $0.441$ & $0.0230 / 0.0396$ & $\mathbf{33.10}$ & $49.28$ \\
\texttt{SN-Bridge} ($M{=}8, \gamma{=}0.5$, default) & $512$ & $2.53\times$ ($64$) & $\mathbf{50.00} / 47.66$ & $\mathbf{0.466}$ & $0.0239 / 0.0566$ & $32.69$ & $51.61$ \\
\texttt{SN-Bridge} ($M{=}8, \gamma{=}1.0$, \texttt{SN-IS}) & $512$ & $2.53\times$ ($8$) & $46.09 / 39.84$ & $0.407$ & $\mathbf{0.0215 / 0.0344}$ & $31.93$ & $49.44$ \\
\midrule
\multicolumn{8}{@{}l}{\textit{(c) MoE 30B-8K (no R3): Bridge temperature $\gamma \in \{0.0, 0.5\}$ at fixed $M = 8$ (with Top-32 SC reference)}} \\
Score Centering (Top-32, full vocab) & $2048$ & $1.00\times$ (---) & $53.12 / 46.88^\dagger$ & $0.476$ & $0.158 / 0.617$ & $30.66$ & $45.00$ \\
\texttt{SN-Bridge} ($M{=}8, \gamma{=}0.0$, MC SC) & $256$ & $1.00\times$ (---) & $50.78 / 49.22$ & $0.482$ & $0.082 / 0.272$ & $33.26$ & $53.96$ \\
\texttt{SN-Bridge} ($M{=}8, \gamma{=}0.5$, default) & $512$ & $2.53\times$ ($64$) & $\mathbf{60.16} / \mathbf{53.91}$ & $\mathbf{0.585}$ & $\mathbf{0.032 / 0.078}$ & $\mathbf{39.31}$ & $\mathbf{58.62}$ \\
\bottomrule
\end{tabular}%
}
\end{center}
\end{table}

\begin{table}[htbp]
\caption{Per-benchmark downstream \texttt{avg@k} (\%) for all unified 4B-8K and 30B-8K ablation checkpoints (\texttt{max\_tokens=8192}, BF16 SGLang).}
\label{tab:app-4b-abl-benchmarks}
\vskip 0.05in
\begin{center}
\resizebox{0.94\textwidth}{!}{%
\begin{tabular}{@{}lcccccccc@{}}
\toprule
Variant & \texttt{MATH-500} & \texttt{AMC 22--24} & \texttt{AIME24} & \texttt{AIME25} & \texttt{AIME26} & \texttt{HMMT25} & \texttt{HMMT26} & \textbf{Avg.} \\
\midrule
\multicolumn{9}{@{}l}{\textit{Dense 4B-8K ablations}} \\
\texttt{SN-Bridge} ($M{=}1, \gamma{=}0.5$) & $83.15$ & $51.21$ & $18.96$ & $19.17$ & $12.71$ & $3.96$ & $11.17$ & $28.62$ \\
\texttt{SN-Bridge} ($M{=}4, \gamma{=}0.5$) & $81.35$ & $52.24$ & $23.75$ & $\mathbf{22.08}$ & $19.38$ & $7.92$ & $11.74$ & $31.21$ \\
\texttt{SN-Bridge} ($M{=}8, \gamma{=}0.5$) & $\mathbf{85.70}$ & $56.72$ & $20.62$ & $21.88$ & $\mathbf{20.83}$ & $8.33$ & $14.77$ & $32.69$ \\
\texttt{SN-Bridge} ($M{=}8, \gamma{=}0.0$, MC SC) & $84.05$ & $\mathbf{59.61}$ & $\mathbf{23.96}$ & $20.00$ & $20.42$ & $7.92$ & $\mathbf{15.72}$ & $\mathbf{33.10}$ \\
\texttt{SN-Bridge} ($M{=}8, \gamma{=}1.0$, \texttt{SN-IS}) & $85.25$ & $55.69$ & $\mathbf{23.96}$ & $19.58$ & $17.29$ & $\mathbf{9.58}$ & $12.12$ & $31.93$ \\
\midrule
\multicolumn{9}{@{}l}{\textit{MoE 30B-8K (no R3) $\gamma$-ablation}} \\
\texttt{SN-Bridge} ($M{=}8, \gamma{=}0.0$, MC SC) & $86.60$ & $63.25$ & $28.54$ & $21.25$ & $11.67$ & $7.29$ & $14.20$ & $33.26$ \\
\texttt{SN-Bridge} ($M{=}8, \gamma{=}0.5$, default) & $\mathbf{88.35}$ & $\mathbf{71.27}$ & $\mathbf{32.29}$ & $\mathbf{24.79}$ & $\mathbf{28.33}$ & $\mathbf{12.71}$ & $\mathbf{17.42}$ & $\mathbf{39.31}$ \\
\bottomrule
\end{tabular}%
}
\end{center}
\end{table}

\paragraph{1. Shadow Count $M$: Variance Reduction vs.\ Logit-Update Ceiling.}
In \cref{tab:app-4b-ablations}(a), performance improves monotonically across $M \in \{1, 4, 8\}$ (\texttt{avg@k}: $28.62\% \to 31.21\% \to 32.69\%$; \texttt{pass@k}: $45.45\% \to 47.00\% \to 51.61\%$), whereas $M{=}16$ collapses late in training (reaching $47.66\%$ at step 544 before spiking from KL $0.038$ to $0.430$ across steps 589--591).
Even in the extreme single-shadow limit ($M{=}1$, $64$ bits/tok---$32\times$ less than Top-32 SC---with symmetric typical-shadow response $w_{\mathrm{eff}}(r_0) = \operatorname{sech}^2(\frac{\gamma}{2}\Delta_0) \le 1.00$), training remains stable ($49.22\%$ peak, $28.62\%$ \texttt{avg@k}, $+2.13$~pp above \texttt{GRPO+ICEPOP}).
Consistent with \cref{prop:bounded} and \cref{thm:asymptotic}, increasing $M$ relaxes the per-token logit-update ceiling linearly ($\frac{(M+1)^2}{4M}: 1.00\times \to 1.56\times \to 2.53\times \to 4.52\times$, shifting the typical-shadow peak from $r_0^*=1$ to $256$) while approaching the unbounded population weight $(p_\theta/q)^\gamma/Z_{\Phi_\gamma}$.
This points to an $M$--$\gamma$ trade-off in which larger $M$ lowers $O(1/M)$ baseline variance at the cost of weaker outlier damping unless $\gamma$ is reduced toward $q$, whereas moderate $M{=}8$ balances variance reduction against implicit outlier damping.

\paragraph{2. Bridge Temperature $\gamma$ and MC Score Centering ($\gamma = 0$) on 4B and 30B.}
Under the moderate-KL 4B-8K regime ($\mathrm{ppo\_kl} \approx 0.023$), \cref{tab:app-4b-ablations}(b) shows that all three $M{=}8$ shadow estimators ($\gamma \in \{0.0, 0.5, 1.0\}$) exceed Top-32 full-vocabulary Score Centering ($31.75\%$) without full-vocabulary softmax in the loss path: $\gamma{=}0.0$ (exact unbiased MC Score Centering, cf.\ \citealp{bai2026regularizedsc} §5.2, requiring only $256$ bits/tok of token IDs) reaches $33.10\%$ ($+1.35$~pp over Top-32 SC), $\gamma{=}0.5$ achieves $32.69\%$ with the highest \texttt{Val-128} peak ($50.00\%$), reward ($0.466$), and shadow \texttt{pass@k} ($51.61\%$), and $\gamma{=}1.0$ reaches $31.93\%$ ($39.84\%$ final \texttt{Val-128}).
We observe the same trend under mild lag (\texttt{DAPO-4096}, \texttt{sync=8}, $M{=}4$, \texttt{s80--96} window / final / KL): $\gamma{=}0$ (\texttt{ST-SC}) achieves $77.60\% / 76.56\% / 0.023$, $\gamma{=}0.5$ achieves $76.30\% / 78.12\% / 0.019$, and $\gamma{=}1.0$ (\texttt{SN-IS}) achieves $75.35\% / 79.69\% / 0.020$.
By contrast, on MoE 30B-A3B without R3 (\cref{tab:app-4b-ablations}(c), \cref{tab:app-4b-abl-benchmarks}), where off-policy routing divergence is severe, the $+8.65$~pp gain of \texttt{SN-Bridge} over Top-32 SC decomposes cleanly: removing Top-32 truncation via same-implementation MC Score Centering ($\gamma{=}0.0$) cuts KL from $0.158 \to 0.082$ and raises \texttt{avg@k} by $+2.59$~pp ($30.66\% \to 33.26\%$; \texttt{pass@k}: $45.00\% \to 53.96\%$), and enabling $\gamma{=}0.5$ cuts KL another $2.6\times$ ($0.082 \to 0.032$) and adds a further $+6.05$~pp in \texttt{avg@k} ($33.26\% \to 39.31\%$; \texttt{pass@k}: $53.96\% \to 58.62\%$), outperforming $\gamma{=}0.0$ on all seven benchmarks.